\documentclass[11pt,letterpaper]{article}
\usepackage[letterpaper,textwidth=6.2in,textheight=8.8in,centering]{geometry}
\usepackage{amsmath,amssymb,amsthm}
\usepackage{booktabs,enumitem}
\usepackage[round,authoryear]{natbib}
\usepackage{xurl}
\usepackage[hidelinks,hypertexnames=false]{hyperref}
\hypersetup{
  pdftitle={Moment-Matching Distillation: Which Moments Give Reliable Student Updates?},
  pdfauthor={Chen Jia},
  pdfsubject={Theory of moment-matching distillation on finite generation trees},
  pdfkeywords={knowledge distillation, imitation learning, moment matching, occupancy measures, policy gradients}}
\newtheorem{theorem}{Theorem}
\newtheorem{lemma}[theorem]{Lemma}
\newtheorem{proposition}[theorem]{Proposition}
\setlist{itemsep=2pt,topsep=4pt}
\newcommand{\EE}{\mathbb E}
\newcommand{\RR}{\mathbb R}
\newcommand{\TV}{\operatorname{TV}}
\newcommand{\range}{\operatorname{range}}
\newcommand{\diag}{\operatorname{diag}}
\title{Moment-Matching Distillation:\\ Which Moments Give Reliable Student Updates?}
\author{Chen Jia\\[2pt]{\small\href{mailto:jiachenwestlake@gmail.com}{\texttt{jiachenwestlake@gmail.com}}}}
\date{}
\begin{document}
\maketitle
\begin{abstract}
Which moments on teacher prefixes tell a student how to update? On a
finite generation tree, two critics can agree on every fitted value and
Bellman residual yet give steps with opposite effects on the same
return. We characterize the terminal rewards for which a fixed representation
recovers the teacher--student return gap or its derivative. With fixed
positive row weights and an exact, unregularized Bellman fit, at most
$k+1$ additional frozen features recover the gap and its derivatives along
$k$ chosen directions at one policy for every terminal reward, even when
the residuals are nonzero. This count is sharp for the prescribed fit and readout.
For a known reward family, we choose one student step by minimizing the
largest linearized fitted gap. A bound on the true worst gap separates
the decrease available to the student from fitting, solver and curvature
errors. Over $T$ executed steps with exact models and solves, bounded
curvature, a fixed velocity scale, and step size $T^{-1/2}$, the best
iterate has at most $O(T^{-1/2})$ further decrease available in its
linearized model. This
does not imply distribution matching: for all $[0,1]$ terminal rewards
the worst gap is total variation, which can stay positive when the student
lacks a direction of motion. With fresh trajectories from both policies,
we also exhibit a fitted objective that equals direct return matching on
every batch. For one unknown reward, we give separate conditions under
which preference comparisons certify a return-improving step.
\end{abstract}
\section{Introduction}
Consider a teacher that always produces the two tokens $(1,0)$, a student
that chooses $1$ with probability $p=\sigma(\theta)$ at both steps, and a
task paying one only for $(1,0)$. At $p=1/4$ the return $J=p(1-p)$
increases with $\theta$: $J'=3/32$. Does a critic fitted at this point
tell us whether descending its teacher-prefix moment will raise $J$?

\begin{figure}[h!]
\centering\small
\begin{tabular}{@{}lcc@{}}
\toprule
At the same actor, with the same task and ridge & Fit $-$ & Fit $+$\\
\midrule
Regularized Bellman Gram; fitted coefficients
   & \multicolumn{2}{c}{$(3/8)I$;\quad $(2/3,0)$}\\
All six fitted Q-values & \multicolumn{2}{c}{$(0,1/2,0,0,2/3,0)$}\\
All six residuals & \multicolumn{2}{c}{$(0,0,0,0,-1/3,0)$}\\
\midrule
Complete fitted derivative $g$ & $+1/32$ & $-1/32$\\
Return slope along $\theta-\eta g$ at $\eta=0$ & $-3/1024$ & $+3/1024$\\
\bottomrule
\end{tabular}
\caption{Same fit, opposite task effects: an exact construction. Rows are root actions $0,1$ and
leaves $00,01,10,11$; $D=(1,2,1,1,2,1)/8$, $\lambda=1/8$. Only the
two-dimensional feature space changes. Equality holds at one policy,
not throughout a neighborhood.}
\label{fig:anchor}
\end{figure}

The second coefficient is zero in both fits. Its derivative is zero
in one but $-1/12$ in the other, where its teacher-prefix moment is
$3/4$. The extra $(-1/12)(3/4)=-1/16$ reverses the update. Neither
an inaccurate solve nor a detached gradient explains the difference.

\begin{samepage}
\begin{theorem}[Identical critic snapshots, opposite student updates]\label{thm:rotation}
There are two full-rank, two-feature critics on this tree with all the
equalities in Figure~\ref{fig:anchor}. They are endpoints of a continuous
family, indexed by $0\le\alpha\le\pi/2$, in which the entire snapshot
stays fixed at this policy but the differentiated moment is
\begin{equation}
 g_\alpha=\{\cos(2\alpha)+\sin(2\alpha)\}/32 .\label{eq:rotation}
\end{equation}
For sufficiently small positive step sizes the return decreases if
$\alpha<3\pi/8$, increases if $\alpha>3\pi/8$, and the step vanishes
at equality.
\end{theorem}
\end{samepage}
Appendix~\ref{sec:rotation} gives the features and the six-row proof.

There are two ways to read this example. The negative conclusion is that
the current fit alone does not determine the quality of the next step;
the features and their induced head derivatives distinguish the two
cases. The constructive question is which quantities a distiller
should represent instead. We ask it for a \emph{family} of terminal tasks:
the features must be chosen before we know which member's return will
be evaluated. A separate head for each reward is allowed; a separate
feature search for each reward is not.

Why does the teacher matter if the task is fixed? The derivative of the
teacher's own return is zero. But the teacher chooses the prefixes on
which the student and teacher are compared. A change of teacher can
therefore change the \emph{fitted} gradient while leaving the true
task gradient fixed. If the distiller instead seeks to reduce its
largest shortfall across tasks, even the identity of the most urgent
task can depend on the teacher. These are different effects; neither
requires that the teacher be optimal.

These critics are fitted to rewards; they are not the adversarial
critics of moment-matching knowledge distillation (MMKD)
\citep{jia2024mmkd}. Our starting point also differs from correcting an actor--critic gradient
\citep{wen2021gap} or differentiating a fitted Bellman solution
\citep{tosatto2020nopg}: we change the representation and keep the
teacher-prefix functional fixed.

Our target is the largest teacher--student gap over a specified reward
family. When the family contains every $[0,1]$ terminal payoff, this is
exactly the total variation distance between their output laws, including
the prompt. Matching one task may leave that distance unchanged.
We therefore separate two decisions:
\emph{which moments to fit}, and \emph{which student step to take}.
Sections~\ref{sec:exact}--\ref{sec:choose} show how to select one critic
space for the entire family by representing the signed occupancies
and their changes with the student. Section~\ref{sec:minmax} uses the
resulting values and slopes to choose a step for the worst gap, without
committing to a single worst task. The feature count is sharp in the
worst case for this readout; along executed steps we can also bound
how much improvement the student's available directions still offer.
A distributional comparison tells
when that step closes the gap and when the actor itself prevents
progress. With fresh trajectories we give a finite-budget version and
identify exactly what the direct estimator does with the same data.

Section~\ref{sec:online} asks a different question: if one unknown reward
generates the comparisons, when do the observations justify a step for
that reward? It is possible to certify a direction without identifying
the entire reward, but some comparison designs reveal not even the sign
of the desired update. Both the known-family and hidden-task results
concern the teacher-prefix functional; neither establishes a sampling
advantage over direct updates or convergence of the conference
algorithm's finite adversarial ascent.

\section{One distillation problem, two critic objectives}\label{sec:method-map}
Fix a finite prompt law, a common vocabulary, a horizon $H$ and a
prefix tree. A policy $\kappa$ chooses an action at each prefix; write
$d_h^\kappa$ for its prefix law and $q_h^\kappa=d_h^\kappa\kappa_h$
for its prefix--action law. Teacher $E$ is fixed and student
$\pi=\pi_\theta$ varies differentiably on an open parameter domain.
Each task pays a single reward $r$ in $[0,1]$ at the last
action. Let $y$ be the corresponding row array, zero before that action.
For $J_r(\kappa)=\mathbb E_{\mu,\kappa}r$, the imitation gap
$\Delta_r=J_r(E)-J_r(\pi)$ is signed. For a nonempty compact family
$\mathcal R$ of legal terminal payoffs our target is
\begin{equation}
 D_{\mathcal R}(\pi)=\max_{r\in\mathcal R}\{J_r(E)-J_r(\pi)\}.
 \label{eq:gap}
\end{equation}
Neither teacher optimality nor membership of the teacher in the
student class is assumed. A singleton reward can give a negative gap;
we do not add a zero reward or symmetrize the family. Stack rows across time and put
$\nu=q^E-q^\pi$; each occupancy has mass one \emph{per time}, so
$\Delta_r=\nu^\top y$, without a factor $1/H$. At early termination one
may pad the path by forced actions, keeping its original reward.

\paragraph{Conference method.}
Conference MMKD \citep[Props.~1--2, Eqs.~(9)--(10), Alg.~1]{jia2024mmkd} uses two
discrepancies: for $\rho=E$ or $\pi$ let
$M_\rho^\gamma(\pi,f)=\sum_{h=0}^{H-1}\gamma^h
\mathbb E_{d_h^\rho}\langle E_h-\pi_h,f_h\rangle$.
The teacher-prefix term compares actions at teacher prefixes; the other
queries what the teacher would do on student prefixes. The original
discount is indicated explicitly. Box~1 paraphrases the published
algorithm rather than substituting an exact best response.

\begin{center}\fbox{\begin{minipage}{.94\linewidth}\small
\textbf{Box 1. Conference MMKD (recap, not the fitted method).}
Start with a pretrained/supervised student and two separately
parameterized critic heads. The objective is
$\min_\theta\max_{\phi_1,\phi_2}
\beta M_E^\gamma(\pi,f_{\phi_1})+(1-\beta)M_\pi^\gamma(\pi,f_{\phi_2})$.
In each round:
\begin{enumerate}[leftmargin=*,nosep]
\item Hold the current student parameters fixed for $N$ stochastic
ascent steps. Use teacher trajectories for the first critic and
student trajectories (with teacher queries) for the second, with steps
$\alpha\beta\eta$ and $\alpha(1-\beta)\eta$.
\item Draw a fresh prompt and teacher/student trajectories. With the
updated heads, take the published actor step
$\theta\leftarrow\theta-\eta[-\beta\widehat G_{\rm off}
+(1-\beta)\widehat G_{\rm on}]$, with the score estimators of their
Eq.~(10). Repeat.
\end{enumerate}
\end{minipage}}\end{center}
The conference convergence analysis (\S3.4) assumes an exact critic
best response at each outer step; Algorithm~1 takes only $N$ ascent
steps. Moreover, the published head can read student hidden states.
The score formula in Eq.~(10) does not document whether the original
software backpropagates through those states. Dropping the second branch
leaves an \emph{adversarial} critic, not a Bellman fit.

\paragraph{Reward-indexed Bellman fit.}
From now on $M=M_E^1$: only the \emph{outer} prefixes come from the
teacher. Define the zero-boundary Bellman operator
$(B_\pi f)_h(s,a)=f_h(s,a)-\sum_{a'}\pi_{h+1}(a'|sa)f_{h+1}(sa,a')$,
with zero continuation at the final action. It is block triangular
with identity diagonal. An ideal critic $Q_r^\pi=B_\pi^{-1}y$
propagates the supplied reward through \emph{student} continuations.
It is defined by recursion even at prefixes never visited by the teacher.

\begin{center}\fbox{\begin{minipage}{.94\linewidth}\small
\textbf{Box 2. Reward-indexed fitted update (object of the results).}
Fix row weights $D=\diag(D_i)$ with $D_i>0$, $\sum_iD_i=1$,
feature columns $\Psi$, a task $y_v$ and $\lambda\ge0$. At a student
policy form $X=B_\pi\Psi$, and obtain a head by minimizing
$\|Xw-y_v\|_D^2+\lambda\|w\|^2$ (full column rank if unregularized).
Form $U_v=M(\pi,\Psi w_v(\theta))$. Differentiate the \emph{whole}
function for a step $\theta-\eta d$, $d=\nabla U_v$ or its projection
onto the specified actor subspace. Freeze the features, not the head.
\end{minipage}}\end{center}
The inner fit and the outer update in Box~2 have different objectives. Optimality of
the inner least-squares fit therefore does not remove its derivative
from the outer step. The design fixes which moments can be represented;
the head and its sensitivity determine which one is used for the given
task. Box~2 gives one update \emph{per task}; Box~3 uses these same
heads to choose \emph{one update for the family}. Teacher prefixes
specify the outer functional, not a logs-only algorithm: the exact
construction uses student continuations and their derivatives, with
enumerable branches, conditional probabilities and candidate payoffs;
its sampled alternatives pay for fresh paths. A hidden true reward
requires a separate observation model (Section~\ref{sec:online}).

\section{From exact teacher moments to a family of fitted tasks}\label{sec:exact}
\subsection{What the exact family measures}
Write $p_\theta$ and $p_E$ for the laws of completed paths, including
the prompt, on the $m$ terminal rows. Put $q=p_E-p_\theta$ on these
rows only. We use $r\in\mathcal R\subset[0,1]^m$ for leaf payoffs and
$y$ for the same payoffs padded with zeros on nonterminal rows. Then
$\nu^\top y=q^\top r$. For a vector $b$ on leaves write
$\sigma_{\mathcal R}(b)=\max_{r\in\mathcal R}b^\top r$.

\paragraph{Bellman identity and exact reward image.}
For every zero-boundary critic $f$, the teacher-prefix functional satisfies
\begin{align}
 M(\pi,f)&=\nu^\top B_\pi f,&
 M(\pi,f)-\Delta_r&=\nu^\top(B_\pi f-y), \label{eq:telescope}\\
 \max_{r\in\mathcal R}M(\pi,Q_r^\pi)
    &=D_{\mathcal R}(\pi)=\sigma_{\mathcal R}(q). &&\label{eq:exact-image}
\end{align}
To see this, sum $B_\pi f$ on paths from the two policies. Under the
student the continuation terms telescope, leaving the initial student
action expectation. Under the teacher they leave the initial teacher
action expectation and the teacher--student action contrasts at all
later teacher prefixes. Subtract to get the first identity; subtract
$\nu^\top y$ for the second. Setting $f=B_\pi^{-1}y$ gives equality
task by task, so the maxima in \eqref{eq:exact-image} are over exactly
the same images of rewards. Maximizing over arbitrary critics instead
would change the problem.

For the full leaf cube the maximizing reward can pay one on each leaf
overrepresented by the teacher and zero elsewhere. Since $\sum_iq_i=0$,
\begin{equation}
 D_{[0,1]^m}(\pi)=\sum_i(q_i)_+
       =\tfrac12\|p_E-p_\theta\|_1=\TV(p_E,p_\theta). \label{eq:tv}
\end{equation}
With a common prompt law this is also the prompt-weighted mean of the
conditional output-law distances. A restricted menu only tests
distinctions expressible by its rewards. What changes when the exact
image is replaced by a single, shared space of fitted critics?

\subsection{Which tasks does one representation serve?}\label{sec:family}
Fix the student, teacher, and fitting rule; change the terminal payoff, not
the features. Let $y_v=\Phi v$, with zero nonterminal rows and terminal
entries $r_v$. The menu $\mathcal V$ is nonempty, with $0\le r_v\le 1$
at every leaf. Take its image $\mathcal Y=\Phi\mathcal V$ compact;
its restriction to terminal rows is the reward set $\mathcal R$.
Neither negatives of rewards nor arbitrary unit vectors are added to
$\mathcal Y$. Each task gets its own head. The question is which tasks
can share the same critic \emph{space}.

The fitted Bellman array is $A_\theta y_v$, where
$A=X(X^\top D X+\lambda I)^{-1}X^\top D$ for ridge (full column rank
when $\lambda=0$). Write $A^*=D^{-1}A^\top D$ on row space,
$t=D^{-1}\nu$, and define the residual of the occupancy weights
\[
 z=(I-A^*)t,\qquad b=\Phi^\top D z,\qquad
 K_{j:}=(\partial_j z)^\top D\Phi,\qquad
 T_{j:}=(\partial_j\nu)^\top\Phi .
\]
All derivatives hold the teacher, $D,\Phi,\Psi,\lambda$ fixed. $T v$
is the true \emph{gap} gradient ($-\nabla J_v$), independent of the
teacher. The bias matrix $K$ can depend on the teacher: changing the
teacher changes the vector on which the derivative of $A^*$ acts.

\begin{theorem}[Legal tasks and update directions]\label{thm:tasks}
Suppose the row operator $A_\theta$ is differentiable and linear in
the reward. At the current actor:
\begin{enumerate}
\item The value-exact tasks are $\{v\in\mathcal V:b^\top v=0\}$.
For directions in a subspace with orthonormal basis matrix $V$, the
gradient-exact tasks are $\{v\in\mathcal V:V^\top K v=0\}$. Exactness
on the entire menu is equivalent to $\partial_u z\perp_D
\operatorname{span}(\mathcal Y)$ for every protected direction $u$.
Value exactness is a separate condition.
\item Let $s(c)=\max_{y\in\mathcal Y}\langle c,y\rangle_D$.
The largest signed directional bias over the legal menu is
$s(-\partial_u z)$, and the largest absolute bias is
$\max\{s(-\partial_u z),s(\partial_u z)\}$. The value analogues replace
$\partial_u z$ by $z$. For the worst projected gradient norm error take
the supremum of the signed bias over all unit $u\in\range V$
(zero for the zero subspace).
\item Put $P=VV^\top$ (or $I$ for a full actor). For each $v$ use
\emph{its own} descent direction $d_v=P\nabla U_v$. The first-order
return improvement is $v^\top Q v$, where
\[
 Q=\tfrac12\{T^\top P(T-K)+(T-K)^\top P T\}.
\]
Positive, zero and negative values mean improvement, no first-order
gain, and reversal, respectively. The biased but beneficial region is
exactly $\{v\in\mathcal V:PKv\ne0,\ v^\top Qv>0\}$.
\end{enumerate}
\end{theorem}
\begin{proof}
Bellman telescoping gives $U_v-\Delta_v=\nu^\top(A-I)y_v
=-\langle z,y_v\rangle_D$. Differentiating with fixed $y_v$ gives
$\nabla U_v=(T-K)v$. This proves the null-space and support statements;
Euclidean norm is the supremum of its linear functionals on the unit
sphere. The return slope along $\theta-\eta d_v$ is $(Tv)^\top d_v$.
Symmetrizing its quadratic form does not change the scalar.
\end{proof}

These tests do not require finitely many rewards. For a finite list
one can scan the entries. For a polytope specified by linear reward
constraints the support calls are linear programs, even for a
noninjective $\Phi$ (equivalently work directly on its image). With
independent $[0,1]$ leaf rewards the two supports simply sum the
positive and negative parts of $D_{ii}(\partial_u z)_i$ on leaves,
separately. For \emph{all-task improvement}, minimizing the quadratic
form on the legal menu is generally not a linear program; checking its
vertices alone need not work. A positive minimum suffices for a
uniform strict margin. A menu containing the zero task can never have
such a margin.

\paragraph{A sign boundary inside the legal cube.}
In one step let $D=I/3$, $\lambda=0$, $\Psi=e_1$ and
$\pi_\theta=(1/3+\theta,1/3+\theta,1/3-2\theta)$, $|\theta|<1/6$.
For any fixed teacher and legal task $r=(1/2,0,x)$, $0\le x\le1$,
the fitted reward is $(1/2,0,0)$. Thus $U'=-1/2$,
$\Delta'=2x-1/2$, and the return slope is $1/4-x$.
The gradient is exact at $x=0$, biased but useful for $0<x<1/4$,
neutral at $1/4$, and harmful for $x>1/4$. The signed bias is $-2x$:
its maximum on the legal menu is zero, whereas its largest magnitude is two. This
example is a calculation, not an estimate of the frequency of reversals.

\paragraph{A different quantifier.}
For a finite list $\mathcal L$ and a \emph{single} unit-ball proposal
$d\in\range P$, the best common true slope is
\[
 \max_{\|d\|\le1,\ Pd=d}\ \min_{v\in\mathcal L}(Tv)^\top d
 =\operatorname{dist}\bigl(0,\operatorname{conv}\{PTv:v\in\mathcal L\}\bigr).
\]
Indeed the closest point of the convex hull bounds every common
margin from above; if nonzero, its unit direction attains that bound
by the projection inequality. If the hull contains zero, taking $d=0$
is optimal. Even tabular exact heads for $r$ and $1-r$ each improve
their own task when the gradient is nonzero; no common step improves both.
Section~\ref{sec:worst} uses the distinction when a worst task is tied.

\paragraph{What fits qualify?}
For a preset $m$ steps of gradient descent on the same half-squared
ridge loss, let $G=X^\top D X+\lambda I$, $F_0=0$, and
$F_{j+1}=(I-\alpha_jG)F_j+\alpha_j X^\top D$ with prespecified
steps $\alpha_j$. Then $w_m=F_m y$ by induction. The theorem applies
to $A_m=XF_m$ with its \emph{own} total derivative; no convergence
to ridge is needed. Without the projection property the zero-ridge
construction below does not automatically transfer. A reward-dependent
stopping time, learned features, or an adversarial neural best response
is not justified by this linearity argument.

\section{Choosing the critic before knowing the task}\label{sec:choose}
\subsection{Adding a column because it reduces residuals}
\label{sec:augmentation}
The opening separation uses positive ridge and changes the second column.
For a different operation---\emph{adding} a column at an unregularized
interpolating fit---there is an exact criterion for any finite horizon
and any actor direction. Write $\nu_\theta(h,s,a)=q_h^E(s,a)-q_h^\pi(s,a)$.
Then $\langle\nu,z\rangle=\sum_{h,s,a}\nu(h,s,a)z_h(s,a)$ is a signed
task pairing, not the fitting inner product
$\langle f,z\rangle_D=\sum_{h,s,a}D(h,s,a)f_h(s,a)z_h(s,a)$.
For $e=Xw-y$, Bellman telescoping \eqref{eq:telescope} gives
\begin{equation}
 U-\Delta=\langle\nu,e\rangle,\qquad
 \partial_u(U-\Delta)=\langle\partial_u\nu,e\rangle+
                           \langle\nu,\partial_u e\rangle .
 \label{eq:body-bridge}
\end{equation}
Thus even exact interpolation at one policy removes only the first term.

\begin{proposition}[Change in directional error under one new feature]
\label{prop:rank-one}
Let $D$ be fixed with full support and $\lambda=0$. Suppose the fixed
features give a differentiable Bellman design $X$ of full column rank
in an actor neighborhood and $Xw=y$ at the actor of interest. Add one
fixed feature with Bellman column $x$ such that $[X,x]$ also has full
column rank there and in a neighborhood. For a fixed actor direction
$u$, put $X_u=\partial_uX$, $X^*=X^\top D$, $P_X=X(X^*X)^{-1}X^*$,
$h=(I-P_X)x/\|(I-P_X)x\|_D$, and let $\delta_u$ denote the complete
derivative of $U-\Delta$ at this actor. With $w$ the original head,
\begin{equation}
 \delta_u([X,x])-\delta_u(X)
    =-\underbrace{\langle\nu,h\rangle}_{\text{task weight}}\,
       \underbrace{\langle h,X_uw\rangle_D}_{\text{captured tangent}} .
 \label{eq:augmentation}
\end{equation}
\end{proposition}

\begin{proof}
Differentiate $X^*e=0$ for the actual least-squares path. At $e=0$
this gives $X^*(X_uw+X\partial_uw)=0$, hence
$\partial_u e=(I-P_X)X_uw$. The enlarged interpolating solution is
uniquely $(w,0)$, so its raw tangent is still $X_uw$: the derivative
of the new Bellman column multiplies zero. The new projector is
$P_X+h\langle h,\cdot\rangle_D$. Subtract the two residual derivatives
and pair with $\nu$ using \eqref{eq:body-bridge}.
\end{proof}

The squared norm of the residual derivative falls by
$\langle h,X_uw\rangle_D^2$, regardless of the task weight. The signed
bias, in contrast, is unchanged if either factor in
\eqref{eq:augmentation} vanishes. If their product is $k$, the
absolute bias improves exactly when $k(2\delta_u(X)-k)>0$. A change of
bias alone need not flip an update: one must also compare it with
$\partial_u\Delta$. This is a criterion for a specified column at a
specified fit, not a procedure for acquiring features or task weights.
For positive ridge $XG^{-1}X^*$ is not generally a projector; the
corresponding derivative instead satisfies
$G\,\partial_u w=-X_u^\top D e-X^\top D X_u w$, with
$G=X^\top D X+\lambda I$.

\paragraph{Better fit, worse update under a trajectory sampling law.}
Now take a two-step tree paying $a_1$, with a teacher choosing $(1,1)$,
a student uniform at the root, and second action $1$ with probability
$p=\sigma(\theta)$ at either prefix. Thus $J=p$. A behavior policy
chooses root action $1$ with probability $64/65$ and then acts uniformly.
Sampling the time uniformly gives the legal, deliberately skewed row
law $D=(2,128,1,1,64,64)/260$. In the preceding row order use
the old feature $\psi=(1/2,1/2,0,1,0,1)$ and add
$z=(-4,1,0,0,0,0)$. At $\theta=0$ both spaces interpolate. The two
residual derivatives are
\[
 e'_o=(-1/4,-1/4,0,0,0,0),\qquad
 e'_n=(-1,-1/16,0,0,0,0).
\]
Indeed, the old Bellman column is $y+t(1,1,0,0,0,0)$ with
$y=(0,0,0,1,0,1)$, $t=1/2-p$; the new Bellman column is $z$.
At $t=0$, $y$ and $z$ are orthogonal. Subtracting the $D$-projection
onto $z$ from $e'_o$ gives $e'_n$. Their squared norms fall from
$1/32$ to $1/104$ while their pairings with $\nu$ rise from $0$ to
$15/32$ (the two root masses of $\nu$ are $-1/2,1/2$). Thus
\[
 \Delta'=-1/4,\qquad U'_o=-1/4,\qquad U'_n=+7/32 .
\]
Every finite positive step using the old gradient increases $J$; every
such step using the new gradient decreases it. The richer fit even has
\emph{strictly smaller residual norm off the anchor}: the old coefficient is
$A=\|y\|_D^2/(\|y\|_D^2+t^2[D_1+D_2])>0$. Its residual pairs with
$z$ as $At(-4D_1+D_2)\ne0$ for $t\ne0$, so it cannot minimize the
enlarged least-squares problem. Full rank follows from the terminal
support of $y$ and the root support of $z$.
Trajectory sampling is therefore compatible with the reversal; this
construction says nothing about its frequency under typical logging.

\subsection{Adding columns because they track the two policies}\label{sec:occupancy-columns}
A large residual component makes a plausible new feature. It need not be
one that matters to the teacher-prefix update. We instead match a vector
determined by the two policies, \emph{before} choosing a task. This requires
more information than the current fit. We quantify both the information
and the consequence of estimating it.

Use the row norm $\|a\|_D^2=a^\top Da$ throughout this section (and its
induced operator norm). Take $\lambda=0$ and a fixed full-support $D$.
Write $B=B_{\pi_\theta}$, $t=D^{-1}\nu_\theta$ and $h=B^{-1}t$.
On a finite tree, $B$ is triangular with identity diagonal in time order;
$B^{-1}$ is one backward recursion. For a fixed feature space $F$, let
$P=P_\theta$ be the $D$-orthogonal projector onto $B_\theta F$.
Then $z=(I-P)t$. The key identity is
\begin{equation}
       (I-P_\theta)B_\theta f=0\qquad(f\in F)
       \quad\text{at every nearby policy.}                 \label{eq:jet-fixed-space}
\end{equation}

\begin{theorem}[Frozen occupancy features]\label{thm:jet-columns}
At an interior anchor $\theta_0$, let $S$ be the span of $k$ orthonormal
actor directions $u_1,\ldots,u_k$, and suppose the student policy is
$C^1$. Add to any fixed initial feature space the following columns,
discarding linear dependencies:
\begin{equation}
 h_0=B_0^{-1}t_0,\qquad
 h_j=B_0^{-1}(t_j-B_j h_0),\quad j=1,\ldots,k ,
 \label{eq:jet-features}
\end{equation}
where the subscript $j$ denotes the directional derivative along $u_j$
at $\theta_0$. Freeze the resulting feature space, including its basis,
before differentiating the fitted moment. With an exact unregularized
fit, $U_v=\Delta_v$ and
$\operatorname{proj}_S\nabla U_v=\operatorname{proj}_S\nabla\Delta_v$
at the anchor, simultaneously for all legal terminal rewards. The fitted
critic need not interpolate any task; at most $k+1$ new columns are used.
\end{theorem}
\begin{proof}
The independent retained columns stay independent after applying any
nearby $B$, so the least-squares projector is differentiable. From
\eqref{eq:jet-fixed-space}, $z=(I-P)(t-Bh_0)$ near the anchor;
the parenthesized term vanishes there. Its derivative along $u_j$ is
$t_j-B_j h_0=B_0h_j$, annihilated by $I-P_0$. Thus $z_0=0$ and
$\partial_{u_j}z=0$. Pair with any fixed reward array in the family
identity $U_v-\Delta_v=-\langle z,y_v\rangle_D$ and use linearity on $S$.
\end{proof}
Adding $h_0$ \emph{alone} always matches the values at the anchor.
If the current task already interpolates, its residual derivative is
orthogonal to $B_0 F$ by the differentiated normal equations; pairing it
with $t_0\in B_0F$ then recovers all its first derivatives. This is the
single-task interpolation argument, not the all-rewards conclusion of
Theorem~\ref{thm:jet-columns}. If $S$ is proper, use
$d=\operatorname{proj}_S\nabla U_v$: the return slope along $-d$ is
$\|d\|^2$, possibly zero. The theorem does not authorize an unprojected
step, positive ridge, or differentiating through the choice of features.

\paragraph{When are all $k+1$ columns necessary?}\phantomsection\label{par:sharp-column-count}
With one decision and the full leaf reward cube, $B=I$ and the fixed
space $F$ has a policy-independent $D$-orthogonal projector $P$.
The value error for payoff $r$ is $-\langle(I-P)t_0,r\rangle_D$;
its derivative along $u_j$ is $-\langle(I-P)t_j,r\rangle_D$.
Each leaf indicator is a legal reward and each $D_i>0$. Testing the
indicators therefore shows that all these errors vanish for every $r$
if and only if $F$ contains $A=\operatorname{span}\{t_0,t_1,\ldots,t_k\}$.
Starting with $F_0$, the minimum number of extra columns is
$\dim(F_0+A)-\dim F_0$: every adequate enlargement contains $F_0+A$,
and extending a basis of $F_0$ to one of that sum attains the count.

For sharpness, take $m=k+2$ actions, $D=I/m$, and the uniform vector
$p^0$. Write $v_j=e_j-e_m$ for $j<m$. Set
$p_\theta=p^0+\sum_{j=1}^k\theta_jv_j$ for $\|\theta\|_1<1/m$, and
$p_E=p^0+\beta v_{k+1}$ for $0<\beta<1/m$; all probabilities are
positive and sum to one. At zero, $t_0=m\beta v_{k+1}$ and the
coordinate derivatives are $t_j=-m v_j$. These $k+1$ independent
contrasts have zero sum. Thus $k+1$ new columns are necessary whether
$F_0$ is zero or consists of all constants. This is a worst-case count for the
prescribed frozen, unregularized fit matching both values and slopes;
it need not hold on a restricted menu, for slopes alone, or for other
estimators.

\subsection{What inaccurate occupancy estimates cost}
Suppose one can compute the student's $B_0,B_j$, knows $D$, but estimates
$t_0,t_j$ by $\widehat t,\widehat t_j$. Use these estimates on the
right-hand side of \eqref{eq:jet-features}, including $\widehat h_0$ in
the second right-hand side. Retain their span exactly. Define
\[
 \Lambda=\sup_{u\in S,\,\|u\|=1}\|(\partial_u B)B_0^{-1}\|_{D\to D},
 \qquad E_0=\|\widehat t-t_0\|_D,\qquad
 E_1=\sup_{u\in S,\,\|u\|=1}\|\widehat t_u-t_u\|_D ,
\]
where $\widehat t_u$ is extended linearly from the basis estimates.
For $S=\{0\}$ take $E_1=\Lambda=0$; only the value bound has content.
\begin{proposition}[Stability of the frozen construction]\label{prop:jet-cost}
At the anchor the absolute value error is at most $\|y_v\|_D E_0$,
and the norm of the projected gradient error is at most
$\|y_v\|_D(E_1+\Lambda E_0)$, simultaneously for every task.
For normalized $D$ and legal rewards, $\|y_v\|_D\leq 1$.
\end{proposition}
\begin{proof}
For the estimated but now fixed space, write
$z=(I-P)(t-B\widehat h_0)$. At the anchor this gives the value bound.
The derivative is
\[
 z_u=-P_u(t_0-\widehat t)
       +(I-P_0)(t_u-\widehat t_u),
\]
because $B_0\widehat h_u=\widehat t_u-B_u\widehat h_0$ belongs to the
projected space. To bound $P_u$, differentiate $PBf=Bf$ for $f\in F$:
$P_uP=(I-P)B_uB^{-1}P$. In the $D$-orthogonal splitting into the range
and kernel of $P$, $P_u$ has zero diagonal blocks (differentiate
$P^2=P$) and adjoint off-diagonal blocks (differentiate $P^*=P$).
Its norm equals that of the displayed off-diagonal block and is at most
$\Lambda$. Pairing $z_u$ with $y_v$ and taking the supremum over unit
$u\in S$ proves the claim. No inverse feature Gram appears in this
exact-arithmetic bound; approximate rank truncation or an inaccurate
head solve is a separate source of error.
\end{proof}

Two checks matter in applying this bound. Ridge cannot supply missing
row coverage (Appendix~\ref{r42-fit-coverage}); even zero residual in
the head's normal equations does not certify its computed derivative
(Appendix~\ref{r42-fit-precision}). The sharp value bounds in
Lemma~\ref{r42-bridge-norm} do not control the moment derivative.

Here is one trajectory budget that supplies $E_0,E_1$. At the fixed
anchor draw $n_E$ independent teacher paths and $n_\pi$ independent
student paths. For path $\tau$ let $I_i$ indicate a visit to row $i$;
at a visited row let $\ell_i$ be the $k$-vector of prefix scores,
the projected log-probability derivative of the path \emph{through its
current action}. Assume positive student probabilities on its active
actions, and known bounds
\[
 R_D^2=\max_{\tau}\sum_{i\in\tau}1/D_i,\qquad
 C\geq \max_{\tau,i\in\tau}\|\ell_i\| .
\]
Estimate $t$ by the difference of the sample means of $D^{-1}I$,
and its $k$ derivatives by the \emph{negative student mean} of the
matrix with row $D_i^{-1}I_i\ell_i^\top$ (zero on unvisited rows).
The finite path-sum score identity gives the stated means. For
$b(n)=(1+\sqrt{2\log(3/\delta)})/\sqrt n$, with probability at least
$1-\delta$,
\begin{equation}
 E_0\le R_D[b(n_E)+b(n_\pi)],\qquad E_1\le CR_D b(n_\pi).
 \label{eq:jet-budget}
\end{equation}
Indeed, for iid Hilbert vectors with norm at most $A$, the expected
norm of the centered sample mean is at most $A/\sqrt n$ by its second
moment. Changing one path changes that norm by at most $2A/n$;
bounded differences gives the extra $A\sqrt{2\log(3/\delta)/n}$.
Apply this to both row means and to the score matrix in weighted
Frobenius norm (which bounds its operator norm); union bound the three
events. Student paths are reused for both means. These are costs per
anchor, not per reward. Small $D_i$ on relevant paths can make the
guarantee uninformative. The update still needs the fitted head and
the teacher-prefix moment derivative; estimating the features does
not estimate that readout for free.

For example, for a fixed candidate, after freezing the estimated columns
one can use a fresh teacher path to differentiate
$\sum_h[g_h(s_h,a_h)-\sum_a\pi_\theta(a\mid s_h)g_h(s_h,a)]$ with the
whole fitted $g$ path live. This is unbiased for the projected gradient
after projecting onto $S$. A bound on the norm of that path derivative gives
a separate sample-mean radius by the same argument. If $d\in S$ has
readout radius $e$ and $\|d\|>e+\|y_v\|_D(E_1+\Lambda E_0)$, then
$\langle d,\nabla\Delta_v\rangle>0$ on the joint event. For a
post-selected task its readout bound must cover the selection as well.
With known candidate rewards a direct comparator can instead reuse the
student paths to average $-r_v(\tau)\ell_{\rm last}$ for the projected
gap gradient. Its summands have norm at most $C$, with no inverse $D$,
teacher paths or head solve. With full enumeration neither method needs
paths. The construction explains how to make a \emph{prescribed moment}
reliable; it does not establish a sampling advantage.

\paragraph{The additional price of ridge.}
Once the (possibly estimated) features are frozen, a positive ridge
changes the actual update, not just the numerical stability of a solve.
Here is a bound in the chosen feature units. Assume a nonempty full-rank
basis. Whiten $X$ as $Z=D^{1/2}X$, let $\sigma=\sigma_{\min}(Z)>0$,
$\gamma=\lambda/(\sigma^2+\lambda)$, and $K=\sup_{u\in S,\|u\|=1}\|Z_u\|_2$
(zero for $S=\{0\}$). Relative to the unregularized fit, the value and
projected-gradient error bounds in Proposition~\ref{prop:jet-cost}
increase by at most
\begin{equation}
 \|y_v\|_D\gamma\|t\|_D,\qquad
 \|y_v\|_D\gamma\left(\sup_{u\in S,\,\|u\|=1}\|t_u\|_D+
                       4K\|t\|_D/\sigma\right),              \label{eq:ridge-price}
\end{equation}
respectively (the gradient assertion is vacuous if $S=\{0\}$).
To see this, in whitened coordinates write
$R_\lambda=(Z^\top Z+\lambda I)^{-1}Z^\top$ and $A_\lambda=ZR_\lambda$.
The singular values give $\|A_\lambda-A_0\|_2\le\gamma$,
$\|R_\lambda\|_2\le1/\sigma$ and
$\|R_\lambda-R_0\|_2\le\gamma/\sigma$. Differentiation gives
\[
 (A_\lambda)_u=(I-A_\lambda)Z_uR_\lambda+
                         [(I-A_\lambda)Z_uR_\lambda]^\top .
\]
Subtract its zero-ridge counterpart and use $\|I-A_0\|_2\le1$ to get
$\|(A_\lambda-A_0)_u\|_2\le4\gamma K/\sigma$.
Apply the product rule to
$(D^{1/2}t)^\top(A_\lambda-A_0)(D^{1/2}y_v)$.
This proves \eqref{eq:ridge-price};
it does not restore projector exactness at positive ridge. In particular,
``small ridge'' is meaningful only relative to the singular values of
the actual basis, and reducing it cannot repair a poor zero-ridge space.
For an explicit example in which changing the row weights changes the
sign boundary at fixed feature units, see Appendix~\ref{r42-ridge-threshold};
its threshold is not a rule for tuning ridge on other features.

\subsection{How far does one choice of features travel?}
Suppose exact columns are frozen at $\theta_0$. On a convex patch of
$\theta_0+S$ suppose $h$ is twice differentiable in the protected
coordinates, $\|D^2 h[u,v]\|_D\le H_2$ for unit $u,v\in S$.
Let $M_0,M_1,\bar\Lambda$ bound $\|B\|$, $\|B_u\|$ and
$\|B_uB^{-1}\|$ throughout the patch. At a displacement $s\in S$,
$r=\|s\|$, the projected gradient error is bounded by
\begin{equation}
 \|y_v\|_D H_2
 \big[M_0 r+(M_1+\bar\Lambda M_0)r^2/2\big].        \label{eq:jet-radius}
\end{equation}
Indeed $f(s)=h_0+Dh_0[s]$ stays in the frozen space, so
$z=(I-P)B(h-f)$. Taylor bounds give
$\|h-f\|_D\le H_2r^2/2$ and $\|\partial_u(h-f)\|_D\le H_2r$;
differentiating and using the projector bound above proves the display.
Thus within a patch with known constants, compare this quantity to the
projected fitted gradient norm before trusting its sign. The patch
bounds themselves are not supplied by the anchor.

In fact \emph{no uniform positive radius follows just from exact
anchor columns, full support and smooth policies}. Take one step, three
actions, uniform $D$, $a=1/32$, $p_0=(1/3,1/3,1/3)$,
$e=(1,-1,0)$ and $f=(1,1,-2)$. Let the teacher be $p_0+a e$ and the
student at $|\theta|<1$ have probability vector
\[
 p_\theta=p_0+a\theta e+2a\rho\log\cosh(\theta/\rho) f,\qquad
 0<\rho<1 .
\]
All probabilities stay positive and the first derivatives stay bounded
uniformly in $\rho$, since $\rho\log\cosh(\theta/\rho)\le|\theta|$. Here $B=I$;
augment constants at zero. Both exact columns belong to the line of
$e$ and it is retained, while $f$ is orthogonal to the resulting space.
For the legal reward $y=(1,0,1)$ we have $e^\top y=1$, $f^\top y=-1$.
The fitted gap derivative stays $-a$, but $J'=a[1-2\tanh(\theta/\rho)]$.
The fitted update is beneficial at zero and harmful at $\theta=\rho$, which
can be arbitrarily close. What diverges is curvature, not inverse
coverage or an anchor solve. This does not rule out a problem-dependent
neighborhood when the anchor margin is strictly positive.

Even with a common second-derivative bound the linear term in
\eqref{eq:jet-radius} cannot in general be replaced by $o(r)$. On the
same tree, use $p_\theta=p_0+b\theta e+a\theta^2 f$, $0<b\le a$,
leaving the teacher, reward and frozen space unchanged. The fitted
gap derivative is $-b$, the true one is $-b+2a\theta$, and the error
has magnitude $2a|\theta|$. Thus matching the anchor derivatives does
not remove the need to compare drift with the actual gradient margin,
even for quadratic, uniformly smooth occupancy paths.

\section{Updating the student against its worst imitation gap}\label{sec:minmax}
Knowing how to improve each reward separately does not yet tell the
distiller which student to deploy. Write $W(\theta)=D_{\mathcal R}(\pi_\theta)$.
Return to the joint leaf laws and put $q=p_E-p_\theta$,
$\mathsf J=Dp_\theta$. Then the \emph{true} affine model of the worst
gap at displacement $s$ is $\sigma_{\mathcal R}(q-\mathsf J s)$.
Instead of differentiating one winning head, we use the fitted values
and slopes of the entire family. The input is a known set of candidate
tasks; no preferred task within it has to be supplied.

\begin{center}\fbox{\begin{minipage}{.94\linewidth}\small
\textbf{Box 3. One student update from reward-indexed moments.}
\begin{enumerate}[leftmargin=*,nosep]
\item At the current student choose an actor subspace $S$, a compact
convex velocity set $\mathcal K\subset S$ containing zero, and
$0<\eta\le1$. All trial segments $\theta+[0,\eta]u$, $u\in\mathcal K$,
must be feasible. Freeze one shared critic basis
(e.g., Theorem~\ref{thm:jet-columns}).
\item Obtain fitted moments $U_r$ and their projected total derivatives
$\widehat g_r\in S$, or estimates with simultaneous errors. Choose a
displacement $s_*\in\eta\mathcal K$ whose model value is within $\tau\ge0$
of the minimum:
\begin{equation}
 F(s)=\sup_{r\in\mathcal R}\{U_r+\widehat g_r^\top s\},
 \qquad F(s_*)\le\min_{s\in\eta\mathcal K}F(s)+\tau . \label{eq:box-step}
\end{equation}
\item For the performance bound, execute $\theta\leftarrow\theta+s_*$;
rebuild or revalidate at the next anchor. If only certified strict
improvements are admissible, use \eqref{eq:observed-decrease} before
moving; a rejected proposal does not count as progress.
\end{enumerate}
\end{minipage}}\end{center}

For a finite menu minimize an epigraph variable subject to one affine
inequality per task. For a continuum, the shared reward-linear fit
gives $U_r=c^\top r$, $\widehat g_r=G^\top r$ in actor coordinates;
then $F(s)=\sigma_{\mathcal R}(c+Gs)$. For the full cube this is a sum
of positive parts, even if the fitted coefficient does not sum to zero.
These are convex problems \citep{boyd2004convex}; a support oracle,
the cost of reading candidate payoffs, and solving to accuracy $\tau$
are part of the method, not consequences of the feature count.
Given $q,\mathsf J$ directly, replace $F$ by its true counterpart and
solve the same problem without a Bellman fit.

\subsection{What part of the teacher discrepancy can the student remove?}
At this anchor define the \emph{remaining linearized gap}
\begin{equation}
 a_{\mathcal R}=\min_{u\in\mathcal K}\sigma_{\mathcal R}(q-\mathsf J u)
 =\max_{r\in\operatorname{conv}(\mathcal R)}
       \{q^\top r-\sigma_{\mathcal K}(\mathsf J^\top r)\}.
 \label{eq:witness}
\end{equation}
Here $\sigma_{\mathcal K}(b)=\max_{u\in\mathcal K}b^\top u$. The
second equality follows by convexifying the reward set (which leaves
its support unchanged) and interchanging min and max for a bilinear
function on two compact convex sets \citep{sion1958minimax}.
A maximizing mixture is a witness: its teacher shortfall minus the
most the allowed student velocities can recover equals $a_{\mathcal R}$.
It need not be one of the named tasks. For the full cube,
\begin{equation}
 a_{\rm cube}=\tfrac12\min_{u\in\mathcal K}\|q-\mathsf Ju\|_1 .
 \label{eq:tv-defect}
\end{equation}
Both $q$ and each law derivative have zero mass. In general
$a_{\mathcal R}\le\min\{W,a_{\rm cube}\}$: a restricted menu may not
notice an unreachable component. These quantities measure the true
model, not an observable fit residual. The unit scale in their definition
is a velocity comparison, not permission to take a unit-length step.

\begin{theorem}[Performance of a step chosen by fitted moments]\label{thm:contraction}
Let $\|u\|\le R$ for $u\in\mathcal K$. Suppose at this anchor,
simultaneously for $r\in\mathcal R$,
$|U_r-\Delta_r|\le\epsilon$ and
$\|\widehat g_r-\operatorname{proj}_S\nabla\Delta_r\|\le\rho$.
Assume the projected gradients of the true gaps are $L$-Lipschitz
on every trial segment. The step in Box~3 obeys
\begin{equation}
 W(\theta+s_*)\le (1-\eta)W(\theta)+\eta a_{\mathcal R}
       +2(\epsilon+\eta R\rho)+\tfrac12L\eta^2 R^2+\tau .
 \label{eq:contraction}
\end{equation}
Independently of a bound on $a_{\mathcal R}$, the following right-hand
side, when negative, certifies strict decrease for the actual proposal:
\begin{equation}
 W(\theta+s_*)-W(\theta)\le F(s_*)-F(0)+2\epsilon+
                 \rho\|s_*\|+\tfrac12 L\|s_*\|^2 . \label{eq:observed-decrease}
\end{equation}
This test uses exact support values or conservative upper and lower
bounds for $F(s_*)$ and $F(0)$, respectively.
\end{theorem}
\begin{proof}
Write $H(s)=\sigma_{\mathcal R}(q-\mathsf J s)$. Comparing each affine
pair before taking the supremum gives
$|F(s)-H(s)|\le\epsilon+\rho\|s\|$. If $u$ minimizes
\eqref{eq:witness}, sublinearity gives
$H(\eta u)\le(1-\eta)H(0)+\eta H(u)=(1-\eta)W+\eta a_{\mathcal R}$.
Let $b=\epsilon+\eta R\rho$. Then
$H(s_*)\le F(s_*)+b\le F(\eta u)+\tau+b\le H(\eta u)+\tau+2b$.
Taylor's inequality for each \emph{true} gap on its legal segment,
followed by a supremum, costs at most $L\|s_*\|^2/2$.
For \eqref{eq:observed-decrease} use this inequality at $s_*$ and
subtract $W=H(0)\ge F(0)-\epsilon$. The latter argument works for
any proposed feasible displacement.
\end{proof}

Theorem~\ref{thm:jet-columns} makes $\epsilon=\rho=0$ for the
population readout at a newly protected anchor. For estimated columns
with exact population readout one can use $\epsilon=E_0$ and
$\rho=E_1+\Lambda E_0$ from Proposition~\ref{prop:jet-cost}, enlarged
by \eqref{eq:ridge-price} for ridge and by any readout uncertainties.
Keeping the same exact columns after a displacement costs value error
at most $M_0H_2\|s\|^2/2$ and derivative error \eqref{eq:jet-radius}
on the specified patch. Thus the costs paid for selecting a critic have
units of \emph{task gap} in \eqref{eq:contraction}.

There are two reasons to decline a step. First, fitting or readout
error can mask a real decrease: a sufficient margin is
$\eta(W-a_{\mathcal R})>2b+L\eta^2R^2/2+\tau$. This can use
$F(0)-\epsilon$ for $W$ if an upper bound on $a_{\mathcal R}$ is
available. Second, even exact information cannot improve the true
linear model if $a_{\mathcal R}=W$: since $\eta\mathcal K\subseteq
\mathcal K$ and $0$ is feasible, $\min_{\eta\mathcal K}H=W$.
Conversely if $a_{\mathcal R}<W$, the comparison direction yields
a strict linear-model decrease at every $0<\eta\le1$.
This distinguishes an information limit from a restriction of the
actor; flatness to first order alone does not rule out nonlinear gains.

The model comparison itself is estimable. With
$\widehat a=\min_{u\in\mathcal K}F(u)$, the same uniform affine error
bound gives $|\widehat a-a_{\mathcal R}|\le\epsilon+R\rho$. Thus
$F(0)-\widehat a$ estimates the available linear decrease
$W-a_{\mathcal R}$ within $2\epsilon+R\rho$. This only evaluates
affine models at unit velocity; it does not require a legal unit policy
step. Use certified optimization bounds for $\widehat a$ if its
minimum is computed approximately.

\paragraph{Repeated execution.}
If at each visited anchor $a_{\mathcal R}\le\bar a$ and the other
bounds hold uniformly for a fixed $\eta$, set
\[
 B_*=\bar a+2\epsilon/\eta+2R\rho+L\eta R^2/2+\tau/\eta .
\]
Iteration of \eqref{eq:contraction} for $t$ executed steps gives
\begin{equation}
 W_t\le(1-\eta)^t W_0+[1-(1-\eta)^t]B_* .\label{eq:iterate-gap}
\end{equation}
This is an upper bound, not convergence to $B_*$ or a promise of
strict decrease at every step. A sign-indefinite menu need not have
$W\ge0$: merely moving a negative gap toward zero is not improvement.

\paragraph{What remains without a reachable teacher.}
\phantomsection\label{par:removable-gap}
Keep the reward menu fixed, but do not assume a common ceiling on
$a_t$, the remaining linearized gap \eqref{eq:witness} at anchor $t$.
Since zero velocity is feasible, $d_t=W_t-a_t\ge0$ is the gap that the
allowed velocities can remove in the affine model. On any run of
$T\ge1$ executed Box~3 steps satisfying Theorem~\ref{thm:contraction}
at their respective anchors, with common bounds $R,L$ and a lower
bound $\underline W$ on $W$, we have
\[
 \min_{0\le t<T}d_t
 \;\le\;
 \frac{W_0-\underline W+
 \sum_{t<T}\bigl(2\epsilon_t+2\eta_tR\rho_t+
                 L\eta_t^2R^2/2+\tau_t\bigr)}
      {\sum_{t<T}\eta_t}.
\]
Indeed, move $\eta_t d_t$ to the left of \eqref{eq:contraction},
sum the successive differences $W_t-W_{t+1}$, and bound the minimum
by the $\eta_t$-weighted mean. Payoffs in $[0,1]$ give
$\underline W=-1$; if the menu contains the zero task, take
$\underline W=0$. With exact values, slopes and solves, a fixed
velocity set of nonvanishing scale and $\eta_t=T^{-1/2}$ for a
prespecified horizon yield
$\min_{t<T}d_t\le(W_0-\underline W+LR^2/2)/\sqrt T$.
This also applies to a direct method solving the same model. Rejected
proposals are not executed steps; the bound does not ensure $T$
acceptances.

For a finite menu, suppose $\mathcal K$ contains a neighborhood of zero
in $S$. Then $d_t=0$ exactly when no direction in $S$ strictly lowers
the linear term of \emph{every currently worst task}. Indeed, if the
affine maximum falls, every active affine term must fall. Conversely,
scale any such direction down into $\mathcal K$: the finitely many
inactive tasks start strictly below $W_t$ and remain there for a
sufficiently short move. Small $d_t$ concerns this velocity set, not
small TV or a small gradient norm; shrinking the set alone can make
$d_t$ small. Unlike Appendix~\ref{r42-on}, this is a statement about
the worst gap over known tasks, not stationarity for one hidden task.

\paragraph{When matching the teacher is possible.}
Use the joint leaf masses as tabular student coordinates in the
relative interior of the probability simplices with fixed positive
prompt masses (omit zero-mass prompts). The Jacobian maps a tangent
velocity to itself and all gaps are affine, hence $L=0$. One need not
give the algorithm the direction to the teacher. Let $\mathcal P_\mu$
be the polytope of joint leaf laws with the given prompt marginals and
choose $\mathcal K=\{p'-p_\theta:p'\in\mathcal P_\mu\}$. This set
depends on the student, not the teacher. Protect the full tangent
space ($k=m-|\operatorname{supp}\mu|$) by Theorem~\ref{thm:jet-columns}.
Since $q\in\mathcal K$, $a_{\rm cube}=0$. Every exact minimizer
therefore gives $\TV(p_E,p_{\theta+s_*})\le(1-\eta)\TV(p_E,p_\theta)$.
For $\eta<1$ all trial endpoints remain interior. At $\eta=1$ evaluate
the affine values by continuity on the closed polytope; the only law
with zero gap for all cube rewards is the teacher's. No derivative at
a boundary is needed.

Fewer features suffice if the discrepancy direction is supplied. If
$q\ne0$, take $\mathcal K=[0,q]=\{\beta q:0\le\beta\le1\}$ in the line
it spans. At most two frozen columns then make $F=H$ on this line by
Theorem~\ref{thm:jet-columns}. Along it,
\[
 W(p_\theta+tq)=(1-t)W(p_\theta),\qquad 0\le t\le1 .
\]
For the full cube, $W>0$ unless the laws agree, so the exact fitted
minimizer takes the endpoint $s_*=\eta q$. At each subsequent anchor
rebuild the columns; TV is exactly $(1-\eta)^t$ times its starting
value after $t$ steps. Stop at equality.
This is a genuine autoregressive policy: sum the mixed joint leaf
masses under each prefix and condition its child masses on their sum
(arbitrary conditionals at zero mass). It is not obtained by mixing
the two next-token policies with the same coefficient at every prefix.
Access here is strong: knowing the two laws lets one sample their
trajectory mixture directly, with no critic and no task labels.
The point of the construction is that the prescribed fitted moments
can realize matching, not that matching requires a critic.

\paragraph{When matching the teacher is impossible.}
Take one prompt and three leaves. Let a full-support student have law
$(1/3+\theta,1/3-\theta,1/3)$, $|\theta|<1/3$, and the teacher law be
$(1/3-b/2,1/3-b/2,1/3+b)$ with $0<b<1/3$.
The third component of $q-\mathsf J u$ is always $b$, even though
$\mathsf J\ne0$. For $|\theta|\le b/2$, $u=0$ makes the other two
components nonpositive. Thus $W=a_{\rm cube}=b$ there, and no feasible
student anywhere has TV below $b$. An exact critic for every legal
reward cannot repair the student's missing direction.

\subsection{Can we identify the worst task or certify a proposed move?}\label{sec:worst}
For a nonempty finite menu, let $W=\max_v\Delta_v$ and
$\widehat W=\max_v U_v$. This maximum is over \emph{tasks}, not over
unconstrained critic parameters. Let $S$ be the allowed actor subspace.
Suppose at the current policy we have simultaneous bounds
\[
 |U_v-\Delta_v|\le\epsilon_v,\qquad
 \|\widehat g_v-\operatorname{proj}_S\nabla\Delta_v\|\le\rho_v,
 \qquad \widehat g_v\in S.
\]
On an enumerable tree one choice is the absolute value and projected
derivative norm of $\langle z,y_v\rangle_D$, with
$\widehat g_v=\operatorname{proj}_S\nabla U_v$. If the features were
estimated, Proposition~\ref{prop:jet-cost} supplies zero-ridge radii
from trajectory budgets. Add the penalties in \eqref{eq:ridge-price}
if using positive ridge, and separately bound any readout errors.
If the values themselves are sampled, use their estimates in place of
$U_v$ and include their sampling errors in $\epsilon_v$. These inputs
cannot be read off a fit residual alone.

\begin{proposition}[Selection, ties, and a finite step]\label{prop:worst}
Put $\ell=\max_v(U_v-\epsilon_v)$,
$\mathcal N=\{v:U_v+\epsilon_v\ge\ell\}$ and
$s_v=(\ell-U_v-\epsilon_v)_+$. Then:
\begin{enumerate}
\item $|W-\widehat W|\le\max_v\epsilon_v$. Every true maximizer
belongs to $\mathcal N$. If the true largest gap exceeds the second
largest by more than $2\max_v\epsilon_v$, the fitted maximum has the
same unique maximizer. An observable sufficient test is that one
lower endpoint strictly exceeds every competing upper endpoint.
\item The derivative of $W$ along $-d$, $d\in S$, is
$-\min_{v:\Delta_v=W}\nabla\Delta_v^\top d$. In particular a positive
value of
\[
 m(d)=\min_{v\in\mathcal N}
        \big(\widehat g_v^\top d-\rho_v\|d\|\big)
\]
certifies strict first-order descent. The best such margin over the
unit ball of $S$ is the distance from zero to the convex hull of the
closed balls $B_S(\widehat g_v,\rho_v)$ for $v\in\mathcal N$.
\item If $\eta\ge0$ and the legal segment to $\theta-\eta d$ has a gradient
Lipschitz bound $L_v$ for each gap, then
\begin{equation}
 W(\theta-\eta d)-W(\theta)
 \le\max_v\left[-s_v-\eta(\widehat g_v^\top d-\rho_v\|d\|)
             +\tfrac12 L_v\eta^2\|d\|^2\right].\label{eq:worst-step}
\end{equation}
A negative right-hand side certifies the step even if the identity
of the worst task changes.
\end{enumerate}
\end{proposition}
\begin{proof}
Take maxima of the value intervals and compare endpoints. Because the
menu is finite, strictly inactive tasks cannot contribute to the
one-sided derivative at zero; the maximum of the active linear terms
gives the formula. Minimizing a linear functional $a^\top d$ over
one error ball gives $\widehat g_v^\top d-\rho_v\|d\|$, and taking
the convex hull preserves its infimum. Apply the closest-point
argument of Section~\ref{sec:family}. Finally
$W-\Delta_v\ge\max(0,\ell-U_v-\epsilon_v)=s_v$; apply the smooth
upper bound to every gap on the segment and take their maximum.
\end{proof}

If the best certified margin is zero, abstain or refine the intervals:
conservative bounds need not rule out a genuinely good step. Sometimes
abstention is necessary even with perfect information. For a one-step
binary student, let the teacher equal the student at the anchor and use
the indicators of the two actions as tasks. Both gaps are zero, but
their nonzero logit gradients are opposites. Descending either alone
\emph{increases} $W$ to first order. Conversely a strictly positive
$m(d)$ implies that sufficiently short legal steps reduce $W$:
outside $\mathcal N$ the finite set of slacks $s_v$ is strictly positive.
Neither test requires that the teacher maximize any candidate return.

\paragraph{A tie at which the choice of step matters.}
To see why Box~3 keeps both winners, take two indicator tasks on the
first and second of three leaves. Use the student probabilities
$(1/3+\theta_1,1/3+\theta_2,1/3-\theta_1-\theta_2)$ at $\theta=0$
and teacher $(1/3+c,1/3+c,1/3-2c)$, $0<c<1/6$. Both gaps are $c$.
On the Euclidean velocity ball of radius $\sqrt2\,c$, a coordinate
step toward either winning leaf leaves the other gap at $c$.
The exact joint model instead minimizes
$\max(c-s_1,c-s_2)$ over the scaled ball. Its unique solution is
$(\eta c,\eta c)$: the smaller coordinate cannot exceed $\eta c$
and both attain it only there. All trial endpoints are feasible;
the true worst gap after the fitted step with exact columns is
$(1-\eta)c$. Unlike the tie at zero, this tie admits strict descent.

\subsection{Online distillation with a fresh trajectory batch at each student}
\label{sec:online-gap}
Must the distiller enumerate the two output laws at every policy? For
the following empirical version of Box~3 one can instead price the
trajectory information directly. This is a statement about learning
the \emph{worst gap over known payoffs}, not about feedback from one
unknown task. It uses the same teacher-prefix population target but a
particular empirical readout, specified here because a different
readout need not give the same update.

At each visited anchor draw $n_E,n_\pi\ge1$ independent whole paths
from their respective policies, conditionally on the past. Fix the
subspace and the feasible set before drawing this batch. Use the row
counts and prefix score vectors of Section~\ref{sec:occupancy-columns}
to form $\widehat t,\widehat t_j$. The fixed positive weights $D$ and
student operators $B,B_j$ are known. Construct the columns in
\eqref{eq:jet-features} from these estimates; remove dependencies and
freeze the basis for an exact zero-ridge solve. To evaluate the fitted
moment on the \emph{same} batch, keep teacher row counts fixed. Weight
each observed student row by the probability ratio of its path prefix
through the current action under the trial vs.\ anchor policy. Denote
the resulting difference in row frequencies divided by $D$ by
$\widetilde t(\theta')$. It equals $\widehat t$ at the anchor with
derivatives $\widehat t_j$. Read out
$\langle\widetilde t(\theta'),P_{\theta'}y\rangle_D$, where
$P_{\theta'}$ projects onto the frozen Bellman design at $\theta'$.
In the population the occupancy readout equals the teacher-prefix
moment by \eqref{eq:telescope}. Its empirical counterpart is not a
separately sampled teacher-prefix action contrast.

\begin{proposition}[Online worst-gap update, with a trajectory budget]
\label{prop:sampled-gap}
Write $\widehat p_E,\widehat p$ for the empirical joint leaf laws, and
$\widehat{\mathsf J}=n_\pi^{-1}\sum_{i=1}^{n_\pi}
\mathbf e_{\ell_i}v_i^\top$ in orthonormal coordinates of $S$, where
$\ell_i$ is the terminal leaf and $v_i$ the projected score of its
\emph{whole} student trajectory. For the specified acquisition and
readout, the fitted affine model in Box~3 is exactly
\begin{equation}
 F(s)=\sigma_{\mathcal R}
      (\widehat p_E-\widehat p-\widehat{\mathsf J}s). \label{eq:shared-model}
\end{equation}
At a common anchor the fitted and direct optimizers therefore see the
same objective. Starting at the same student, they take the same steps
path by path if they use the same solver and tolerance, with coupled
batches, subspaces, feasible sets, step scales, randomization, tie
rules and acceptance decisions.

Fix a horizon $T\ge1$ and $0<\delta<1$. Assume positive student
probabilities on a fixed active support, a common bound $\|v_i\|\le C$
at every visit, and the feasible-segment and curvature conditions of
Theorem~\ref{thm:contraction}. Set
\[
 A(n)=\frac{\sqrt m+\sqrt{2\log(3T/\delta)}}{\sqrt n},\qquad
 \epsilon=\{A(n_E)+A(n_\pi)\}/2,\qquad \rho=C A(n_\pi).
\]
With probability at least $1-\delta$, \eqref{eq:contraction} and
\eqref{eq:observed-decrease} with these radii hold simultaneously for
all visited steps up to $T$, including data-dependent maximizing
tasks. If Box~3 executes $T$ such steps under the uniform bounds in
\eqref{eq:iterate-gap}, that bound holds with these same radii.
\end{proposition}
\begin{proof}
At the anchor $P\widehat t=\widehat t$. Differentiate
$PB\widehat h_0=B\widehat h_0$ with $\widehat h_0$ fixed to obtain
$P_j\widehat t=(I-P)B_j\widehat h_0=(I-P)\widehat t_j$. The last
equality uses the retained derivative column. Both $P$ and $P_j$ are
 self-adjoint under the fixed $D$. Thus the fitted value and its
$j$th derivative are $\langle\widehat t,y\rangle_D$ and
$\langle P\widehat t_j+P_j\widehat t,y\rangle_D
=\langle\widehat t_j,y\rangle_D$. Terminal rewards pick out
$(\widehat p_E-\widehat p)^\top r$ and
$-(\widehat{\mathsf J}^\top r)_j$. These are identities for all rewards
on each batch. No independence between selection and readout is needed.

Condition now \emph{before} sampling at an anchor. For a visit to leaf
$i$ with score vector $v$, the random row is
$\mathbf1_{\{\ell=i\}}v$; its mean is the $i$th derivative row of the
student law by the path score identity. Let $H_i$ denote its row mean
in an iid batch of size $n$. Since exactly one row is visited,
$\sum_i\mathbb E\|H_i-\mathbb E H_i\|^2\le C^2/n$. Cauchy--Schwarz
bounds the expected sum of row error norms by $C\sqrt{m/n}$.
Replacing one path changes that sum by at most $2C/n$; bounded
differences gives the upper bound $C A(n)$ with failure probability
$\delta/(3T)$. Apply the same calculation with $v=1$ to the two
empirical leaf laws. Each law error has zero total mass, so its
pairing with any $[0,1]$ reward costs at most half its $\ell_1$ norm.
For the derivative use the sum of row norms \emph{without} a half:
the empirical mean score need not be zero. Union bound the three
conditional events at each of at most $T$ visits. This covers the
entire cube, so neither reward selection nor optimization of the
model requires a second union bound.
\end{proof}

\paragraph{A proposed decrease with no change in the true gap.}
\phantomsection\label{par:constant-task}
Let the only task pay $r\equiv1$ in a one-decision Bernoulli tree.
Both policies always earn one, so the true gap and its derivative
are identically zero. In \eqref{eq:shared-model} the intercept also
vanishes, since both empirical leaf laws have mass one. But with one
student draw $A$ at $p=1/2$, its logit score is $A-p=\pm1/2$.
The empirical gap slope is its negative. On $[-0.1,0.1]$ either draw
therefore yields $\min_s F(s)-F(0)=-0.05$, while $W(\theta+s)-W(\theta)=0$
for every $s$. The fitted and direct models agree even on this spurious
decrease. The signed array in \eqref{eq:shared-model} need not have
zero mass away from $s=0$; maximizing its pairing over the reward cube
does not in general compute TV between empirical probability laws. Proposing a
minimizer is not certifying it: on the simultaneous error event the
right-hand side of \eqref{eq:observed-decrease} cannot be negative for
this task. Replacing $r$ by $r-b$ in the score estimate changes the
estimator, not the population gradient. Here $b=1$ removes the noise
exactly. The centered direct estimator therefore need not agree on each
batch with the unmodified fitted readout.

For example, if $n_E=n_\pi=n$, the sampling contribution to $B_*$
in \eqref{eq:iterate-gap} is at most
$2(\eta^{-1}+RC)A(n)$. To keep this contribution below or equal to a
chosen $\zeta>0$, it suffices to take
\[
 n=\left\lceil
 4(\eta^{-1}+RC)^2\big(\sqrt m+\sqrt{2\log(3T/\delta)}\big)^2/\zeta^2
 \right\rceil .
\]
This charges up to $Tn$ trajectories from \emph{each} policy, in
addition to Bellman recursions and support optimization. The direct
comparator needs teacher counts too: a worst task depends on teacher
values. It does not need a fitted head or the Bellman operators.
The bound can be prohibitive for exponentially many leaves; full table
access permits direct enumeration instead. Nor does tabular mixing
guarantee a uniform score bound as leaf probabilities approach zero.
A fixed finite budget does not promise exact distribution matching.

\paragraph{When only a finite menu matters.}
For a menu of $M\ge1$ specified rewards, one need not estimate every
leaf accurately. In the same proposition one may instead use
\[
 b(n)=\sqrt{\frac{\log(6MT/\delta)}{2n}},\qquad
 \epsilon=b(n_E)+b(n_\pi),\qquad
 \rho=\frac{C(1+\sqrt{2\log(3MT/\delta)})}{\sqrt{n_\pi}} .
\]
Indeed for each reward $r$, the two return averages are means of
$[0,1]$ variables (two-sided Hoeffding). The student vector
$r(\ell)v$ has norm at most $C$: its centered sample mean has expected
norm at most $C/\sqrt{n_\pi}$ and replacing one path changes the norm
by at most $2C/n_\pi$. Conditional on the past, give each of the
three deviations failure probability $\delta/(3MT)$; union over the
menu and visits. This trades the number of leaves for a logarithmic
dependence on the number of tasks in the sampling radii, not in the
cost of forming the Bellman basis or evaluating all candidate payoffs.
Use the menu or cube guarantee chosen in advance, or split the failure
budget if both are needed simultaneously.

\paragraph{Keeping the teacher-prefix readout.}
One can instead sample the action contrast of Box~2 itself for a fixed
menu of $M$ tasks. At each of at most $T$ visits choose $S,\mathcal K$
before acquisition. Obtain the frozen columns from $n_E,n_\pi$ fresh
paths as above, fit each critic $f_r$ exactly without ridge, and use
\eqref{eq:jet-budget} at failure level $\delta/(2T)$ to obtain upper
bounds $\bar E_0,\bar E_1$. This requires the stated prefix-score and
row-coverage bounds, not just a bound on the final score. Now draw
$\ell\ge1$ additional independent teacher paths. On each compute
\[
 Z_r=\sum_h\left[f_r(s_h,a_h)-\sum_a\pi(a\mid s_h)f_r(s_h,a)\right],
 \qquad Y_r=\nabla_S Z_r .
\]
Hold the teacher path and basis fixed, but differentiate both the head
and the student action expectation. Conditional on acquisition, the
path means are unbiased for the population $U_r,\nabla_S U_r$: the
finite teacher path law has no actor derivative. Before this extra draw,
use the tables to bound $|f_r|\le A$, $\|\nabla_S f_r\|\le D_f$ and
$\sum_a\|\nabla_S\pi(a\mid s)\|\le\Gamma$ over all relevant rows and
tasks. Then $|Z_r|\le V=2HA$ and $\|Y_r\|\le G=H(2D_f+A\Gamma)$
by the product rule.

Use the two sample means as the inputs to Box~3. Set
$c_\ell=(1+\sqrt{2\log(4MT/\delta)})/\sqrt{\ell}$. The conditional
mean-norm and bounded-differences argument above costs at most
$\delta/(4MT)$ for each of the two readouts per task and visit.
Combining those events with Proposition~\ref{prop:jet-cost}, with
probability at least $1-\delta$ Theorem~\ref{thm:contraction} applies
at all visits with
\[
 \epsilon=\bar E_0+V c_\ell,\qquad
 \rho=\bar E_1+\Lambda\bar E_0+G c_\ell .
\]
Use a known upper bound on $\Lambda$; the iterated formula further
requires uniform bounds along the executed path. This version charges
up to $T(n_E+\ell)$ teacher and $Tn_\pi$ student paths, besides the
table operations. Direct matching can reuse the acquisition batches
without these extra paths. Unlike \eqref{eq:shared-model}, this
teacher-prefix estimate need not equal the direct objective on a
realized sample.

\section{Application: when only one task generates feedback}\label{sec:online}
Worst-gap distillation protects a family of named tasks. Preferences
pose a different problem: only one member $v_\star$ determines utility
and its identity is hidden. This is not the same as minimizing the
maximum teacher shortfall. In particular, for a known $v_\star$ the
true return gradient needs no teacher values. We give two uses of the
preceding results that make the price of not knowing the task explicit.

First, suppose comparisons give a set $\mathcal C$ containing the true
task on a stated event. Select a center $c\in\mathcal C$, fit its head
and freeze a proposed descent vector $d\in S$. Suppose the following
bounds cover the selected center and direction on the same event:
\[
 \|d-\operatorname{proj}_S\nabla U_c\|\le a,\quad
 d^\top(\nabla U_c-\nabla\Delta_c)\le A_B,\quad
 \sup_{v\in\mathcal C}d^\top(\nabla\Delta_c-\nabla\Delta_v)\le A_R .
\]
The costs are readout noise, structural bias and reward ambiguity.
For example the middle cost is bounded by the signed pairing
$-\langle\partial_d z,y_c\rangle_D$, or by a uniform structural
gradient bound times $\|d\|$. The last cost needs directional
information on the retained tasks, not merely their names. By adding
and subtracting the center gradients and applying smoothness on the
legal segment, the true return gain obeys
\begin{equation}
 J_{v_\star}(\pi_{\theta-\eta d})-J_{v_\star}(\pi_\theta)
 \ge\eta(\|d\|^2-a\|d\|-A_B-A_R)-L\eta^2\|d\|^2/2 .
 \label{eq:accept}
\end{equation}
Accept only a positive lower bound. A single accepted step improves the
true return, but the rule may always reject. Repeated use needs bounds
conditional on the past with summable failure probabilities or valid
simultaneously at all stopping times.

Second, if a finite candidate menu has distinct, observably separated
preference profiles, repeated comparisons can identify the task.
The same-batch readout of Proposition~\ref{prop:sampled-gap} then
becomes the direct sample gradient for that task. Appendix~\ref{app:one-task}
gives an explicit label and trajectory budget to reach projected
stationarity under bounded scores, smoothness and feasible steps. It
also gives a worked, noisy example of the different acceptance test
\eqref{eq:accept}. Neither conclusion implies that preferences determine
the output law or that an arbitrary online critic will improve.

What if the observations cannot separate the tasks? In
Proposition~\ref{r42-rew-lower}, opposite scalar gradients induce the
same transcript under every permitted query: even an almost surely
finite, data-dependent stopping time cannot reveal the missing sign.
Conversely, a chosen direction can be identified without identifying
the whole gradient (Proposition~\ref{r42-rew-geometry}).
Appendix~\ref{r42-rew-design} separates an iid query design's population
bound from a bound in the realized design for adaptive queries.
For repeated use, Proposition~\ref{r42-on-safe} protects accepted
steps but permits perpetual rejection. Theorem~\ref{r42-on-progress}
changes the rule: it needs an error radius for the full gradient and
its prescribed feasible step. Its finite-stopping procedure also needs
finite-cost refinement at every visited point. Neither result is a
progress theorem for Box~3 or for conference MMKD.

\section{Relation to prior work and limits of the result}\label{sec:perspective}
\paragraph{What is specific to distillation?}
The moment formulation of imitation gives discrepancies with which to
bound or close the imitation gap \citep{swamy2021moments}. Conference
MMKD uses two such discrepancies for adversarial distillation
\citep{jia2024mmkd}. We retain its teacher-prefix action contrast.
The teacher plays two distinct roles. For one known reward, the true
gradient needs no teacher, but the bias of the fitted gradient can depend
on the teacher through its prefix occupancies
(Theorem~\ref{thm:tasks}). For a family of rewards the teacher also
defines the target: its output law enters the choice of worst task,
and the student's available directions determine how much of that
discrepancy can be removed (Theorem~\ref{thm:contraction}).
TV duality, convex minimax and distributional mixing
are classical. The link here is a critic space chosen for the whole
family and a step chosen by its moments, whose errors are charged to
the true gap.

\paragraph{Why not just a policy-gradient correction?}
Compatible critics recover the policy gradient by matching specified
score directions \citep{sutton1999policy}. \citet{wen2021gap} isolate
the difference between actor--critic and policy gradients and recover
the latter under particular critic and on-policy weighting conditions.
Here even the \emph{complete} derivative can fail: the fitting law is
fixed, the readout is over teacher prefixes, and the Bellman design
moves with the student. Nor is complete differentiation of a fitted
solution itself new \citep{pedregosa2016hyperparameter,tosatto2020nopg}.
Bellman-residual features can improve a fixed-policy value-error bound
under a stationary norm \citep{parr2007feature}; that guarantee does not
control the signed pairing in Proposition~\ref{prop:rank-one}.
\citet{kallus2020efficient} use occupancy ratios and their derivatives
for statistically efficient off-policy gradient estimation. Our signed
teacher-minus-student weights are used for a different purpose: choose
a frozen critic space in which an existing moment has the right
derivative for many tasks. We establish no efficiency bound relative
to their estimator; in our access model direct evaluation is available.

\paragraph{Preferences and multiobjective descent.}
Reward-guided KD, reward-indexed values and preference uncertainty
are already present in the precursor \citep{jia2025pbkd}. The question here
is whether available information justifies one particular local update.
The convex-hull direction is a standard multicriteria descent device
\citep{bento2012steepest}; our use of it accounts for uncertainty both
in which teacher-relative gaps are active and in their slopes.
When one hidden reward determines utility, the analogous question is
instead whether all tasks consistent with the comparisons support the
proposed step (Section~\ref{sec:online}).

\paragraph{What remains open.}
The feature rule needs student continuation derivatives and teacher
coverage; a small residual supplies neither. Obtaining these cheaply
on a partially observed text tree, or protecting the next policy without
curvature bounds or new features, remains open. Transferring the result
to conference MMKD would require the finite critic-ascent map, any
shared-feature derivative, and the second outer branch. The results
compare mathematical updates on finite trees. They do not predict how
often a learned neural critic gives a harmful step or whether an update
improves generated text.

\paragraph{Acknowledgments.}
Comments on earlier drafts suggested the rotating feature family, the
rank-one interpretation, the nonuniform fitting law realizable by
trajectories, and the use of occupancy weights and their derivatives
across a reward family. They also prompted the one-decision necessity
argument, the best-iterate bound, and the constant-reward example for
the sampled objective.

\label{main-text-end}
\clearpage
\appendix
\section{Construction and proof of Theorem~\ref{thm:rotation}}
\label{sec:rotation}
Use the fitted update of Box~2 and write $G=X^\top D X+\lambda I$.
If $\Psi w$ were
the task Q-function \emph{throughout a neighborhood}, $U=\Delta$ there
by telescoping, and the complete derivatives would agree.

\paragraph{Construction.}
On the binary tree of Figure~\ref{fig:anchor}, use the row order in its
caption. Fix $p_0=1/4$, $D=(1,2,1,1,2,1)/8$ and $\lambda=1/8$. Use
the fixed features below, with root and terminal entries specified as
functions of the respective action prefixes:
\[
\begin{array}{c|ccc}
 &\psi^1 &\psi^0 &\psi^2\\ \hline
 h=0 &a_0(1-p_0)&1-a_0&a_0\\
 h=1 &a_0(1-a_1)&1-a_0&0
\end{array}
\]
For $0\le\alpha\le\pi/2$, set
$\Psi_\alpha=(\psi^1,\cos\alpha\,\psi^0+\sin\alpha\,\psi^2)$.
Each design has column rank two. At the logit of $p_0$, every $\alpha$
has the same $G$, $w$, fitted Q and residual in Figure~\ref{fig:anchor},
but the complete actor derivative varies as in \eqref{eq:rotation}.

\begin{proof}
Put $t=p-p_0$, $c=\cos\alpha$, $s=\sin\alpha$. If $e_i$ denotes the
$i$th row unit vector (numbered $1$ to $6$), then
$X_1=t e_2+e_5$, $X_\alpha=c(e_3+e_4)+s e_2$, and $y=e_5$.
The two columns are independent since only the first touches row 5
and the second never vanishes. Their normal equations are
\[
  G=\tfrac14
  \begin{pmatrix}1+t^2&ts\\ts&1\end{pmatrix}+\lambda I,\qquad
  Gw=(1/4,0)^\top .
\]
At $t=0$, $w=(2/3,0)^\top$. With $\alpha$ held fixed and $p'=3/16$,
$G w'=-G'w$ gives $w'_1=0$ and $w'_2=-s/12$.
The two outer feature moments are $(1-p)(1-p_0)+p$ and
$(1-p)(s-c)$. The product rule therefore gives
$g_\alpha=1/32-s(s-c)/16$, which is \eqref{eq:rotation}. The return
slope is $-J'g_\alpha$ with $J'=3/32>0$.
\end{proof}

The second Bellman column moves from the terminal rows $e_3+e_4$ to
the root row $e_2$. This changes the two-dimensional subspace, not
merely its coordinates: an orthogonal change of basis within the same
space would leave an isotropic ridge fit unchanged.

Only the \emph{snapshot} is insufficient. Even a rule given the task,
teacher, actor, weights, ridge, current Gram, coefficients and all fitted
Q-values and residuals cannot give the correct binary verdict at both
endpoints if it is not told the selected map, fitted sensitivity or actual
direction. The same input has opposite correct answers; randomizing yields
worst-endpoint success at most $1/2$. An abstaining rule, an observer of
the features, or a direct evaluation of the supplied reward along a
known direction is not subject to that restriction.

For Fit $+$ ($\alpha=\pi/2$) the step is beneficial for $0<\lambda<1/2$,
zero at $1/2$, and harmful above it, in these fixed feature units. At the
other endpoint ($\alpha=0$) the current residual tends to zero with $\lambda$, but
the derivative error tends to $9/64$: at that endpoint
$w_1=(1+4\lambda)^{-1}$, $w'_1=w'_2=0$ at the anchor, and the
first feature moment has derivative $3/64$ while $\Delta'=-3/32$.
Changing the scale of the features changes effective regularization. The
rotation shows a sign boundary inside one family, not how often neural or
random features fall on either side. At $\lambda=1/8$, direct descent
on the true gap gives $d=-3/32$ and return slope $9/1024$; its larger
gain at the same $\eta$ reflects a larger displacement, not better sample
efficiency.

\section{Online identification and updating for one unknown task}\label{app:one-task}
\subsection{A stopping guarantee for an identifiable finite menu}
\label{app:stopping}
Suppose first that the true candidate is known. Apply the empirical
acquisition and readout of Section~\ref{sec:online-gap} at each visited
anchor. For this single task the fitted derivative in coordinates of
the fixed $S$ is, path by path,
\begin{equation}
 d=-n^{-1}\sum_{i=1}^n r(\tau_i)v_i. \label{eq:shared-readout}
\end{equation}
This is the coefficient of $s$ in \eqref{eq:shared-model} for a
singleton reward. Teacher values cancel from the update. One teacher
path suffices for the algebraic identity, not for estimating a
population value or ordering several unknown gap values.

\begin{proposition}[Stopping cost for one known candidate]\label{prop:online}
At every visited anchor assume positive student probabilities, the
conditions for the same-batch identity, $\|v_i\|\le C$ with $C>0$,
and an $L$-Lipschitz projected return gradient along every proposed
legal step in the fixed affine subspace, $L>0$. All steps below must
be feasible. For tolerance $\xi>0$ and $0<\delta_g<1$, set
\[
 N=1+\lceil32L/(3\xi^2)\rceil,\qquad
 n=\left\lceil16 C^2(1+\sqrt{2\log(N/\delta_g)})^2/\xi^2\right\rceil .
\]
Stop if $\|d\|\le3\xi/4$; otherwise move to $\theta-d/L$. Use at most
$N$ attempts with fresh batches, reporting inconclusive at the cap if
the test has not passed. With probability at least $1-\delta_g$, the
procedure stops with $\|\operatorname{proj}_S\nabla J\|\le\xi$ and
every accepted step improves the return.
\end{proposition}
\begin{proof}
Conditional on the past the path summands in \eqref{eq:shared-readout}
have norm at most $C$ and mean equal to the true projected gap
gradient. The mean error has expected norm at most $C/\sqrt n$ and
changes by at most $2C/n$ under one path replacement. A bounded
differences bound and union over $N$ attempts give error $\le\xi/4$
throughout on the claimed event. At stopping use the triangle
inequality. Otherwise the gain is at least
$(\|d\|^2/2-\|d\|\xi/4)/L>3\xi^2/(32L)$ by smoothness.
Since the return lies in $[0,1]$, $N$ accepted steps are impossible.
\end{proof}
This charges at most $Nn$ student and $N$ teacher paths for the fitted
construction. The direct method dispenses with the teacher paths and
the head solves. Stationarity here is not optimality.

For an unknown member of a finite named menu, fix $m_0$ ordered
response pairs before collecting any labels. Entry $i$ of $p_v$ is
the candidate's known Bradley--Terry probability that the first response
wins. Assume different candidates' profiles have pairwise
$\ell_\infty$ distances at least $\kappa>0$. Obtain at least
$\lceil9\log(2m_0/\delta_r)/(2\kappa^2)\rceil$ independent Bernoulli
labels per pair, $0<\delta_r<1$. Hoeffding's inequality and a union
bound put every empirical coordinate within $\kappa/3$ of its true
probability with probability at least $1-\delta_r$; the nearest
profile is then uniquely the true one. With fresh trajectories the
combined failure probability is at most $\delta_r+\delta_g$. This is
also a valid identification stage for the direct comparator. A log
sorted by winner or lacking distinguishing pairs does not provide
these observations.

\subsection{A finite-budget directional test with noisy actor trajectories}
\label{app:validation-example}
This worked example derives a label and trajectory budget for one
attempt at \eqref{eq:accept}. Teacher states are random and the two
candidate tasks disagree before comparisons. The budget is calculated
from the specified laws, not from observed trajectories; the example
does not give a refinement procedure for every actor.

\paragraph{The task and fitted direction.}
There is one prompt and a two-step binary tree. Teacher and student both
toss a fair coin at the root. The teacher chooses action $1$ at the next
step. The student is uniform after root action $0$; after root action $1$
it chooses $1$ with probability $1/2+\theta$, $|\theta|<1/2$.
Let $s\in\{+1,-1\}$ index the terminal reward that is one on the path
$(1,1)$ or $(1,0)$, respectively, and zero otherwise. These are two
candidates, not observations of the true reward: the public reward features
are the two path indicators and the parameters their two coordinate vectors.
The two possible critic columns are also public; after selecting a center
we hold its column fixed throughout differentiation. Write
$q_s=1/2+s\theta$. Then $J_s=q_s/2$: the two returns have opposite
derivatives and the common segment curvature bound is $L=0$.

Use uniform fitting weight on all six rows, $\lambda=1/8$, and a
one-column feature $\psi_s$ equal to the selected candidate's terminal
indicator and zero at the root. Its Bellman column is $-q_s$ on root
action $1$, one on the rewarded terminal row, and zero elsewhere.
Thus the exact fitted coefficient is
$w_s=(1+q_s^2+6\lambda)^{-1}$. At $\theta=0$, $w_s=1/2$ and
$w_s'=-s/4$. The action-summed derivative from one fresh teacher
trajectory is zero on root action $0$ and, on root action $1$, equals
\[
 c_s=-s w_s+(\mathbf 1_{\{s=+1\}}-q_s)w_s',
 \qquad c_+=-5/8,\quad c_-=3/8 .
\]
In particular $\mu_s:=U_s'=c_s/2$ and the conditional variance is
$c_s^2/4>0$ for either selected center. Dropping the fitted-head
derivative would change both nonzero outputs.

\paragraph{An observable upper bound on structural error.}
Fix the fitting rule, center and realized direction $d$ before drawing
independent validation batches, one from each policy. The coefficient
$w_s(\theta)$ remains differentiable. With $e=B_\pi\psi_s w_s-y_s$, use primes for complete
$\theta$-derivatives and $S_h=\sum_{j=0}^h\partial_\theta
\log\pi_\theta(a_j\mid s_j)$. Set
\[
 Z_E=\sum_h e'_h,\qquad Z_\pi=\sum_h(e'_h+e_h S_h).
\]
Differentiating the finite path sum $\langle\nu_\theta,e\rangle$ gives
$\mathcal E_s(d)=d(\EE_E Z_E-\EE_\pi Z_\pi)$: only the student
occupancy contributes a score. No true reward is used.
For either validation trajectory, let $A$ indicate that root action $1$
was taken and $T$ that the candidate's rewarded terminal row was visited. At this anchor
$e=-1/4$ on the active root row and $-1/2$ on the rewarded terminal
row. Their derivatives are $-3s/8$ and $-s/4$. The root score vanishes,
and the terminal score on a rewarded row is $2s$. Consequently
\[
 Z_E=-s(3A/8+T/4),\qquad Z_\pi=-s(3A/8+5T/4).
\]
Their range widths are at most $5/8$ and $13/8$, respectively.

\paragraph{Acceptance rule and finite budget.}
Fix $0<\delta<1$ and set $t(n)=\sqrt{\log(8/\delta)/(2n)}$.
Use four disjoint batches with predetermined positive sizes; write
$t_i=t(n_i)$ for $i=p,a,E,\pi$.
\begin{enumerate}
\item The protocol permits repeated fresh BTL labels on the specified
ordered pair $(1,1)$ versus $(1,0)$; it does not extract these labels
from an arbitrary log. Request $n_p$ such labels.
Their success probability is $\sigma(s^\star)$.
Select $+$ if $\bar Y_p-t_p>1/2$, or $-$ if
$\bar Y_p+t_p<1/2$; otherwise keep both rewards and abstain.
This confidence-set rule leaves the true reward in the set on the
label concentration event. In the singleton case the centered support
term is exactly zero, without estimating a reward Jacobian.
\item Draw $n_a$ fresh teacher actor trajectories and let $d$ be the
mean of their fitted derivatives. Put $b=5t_a/8$. Freeze $d$.
Using $n_E$ additional teacher and $n_\pi$ student trajectories, form
\[
 b_v=(5t_E+13t_\pi)/8,\qquad
 A_B=d(\bar Z_E-\bar Z_\pi)+|d|b_v .
\]
\item Accept $\theta^+=-d/2$ only if
$m=d^2-b|d|-A_B>0$; otherwise abstain. The segment is legal since
$|d|\le5/8$. All candidate evaluations, the head and its derivative
here use a six-row, one-coordinate rational calculation. We use exact
arithmetic; an implementation with rounding must bound these errors
and round the uncertainty penalties outwards.
\end{enumerate}
Two-sided Hoeffding bounds, applied conditionally after each selection
to independent whole trajectories or fresh labels, give one event with
probability at least $1-\delta$ for the means drawn (union bound).
On it, whenever the label stage selects a singleton, it is correct,
$|d-\mu_s|\le b$, and
$0\le A_B-\mathcal E_s(d)\le 2|d|b_v$. Thus an accepted step improves
the true return by at least $m/2$. This is a joint guarantee, not a
probability conditional on acceptance.

More explicitly, put $\gamma=\sigma(1)-1/2$.
If $n_p>2\log(8/\delta)/\gamma^2$ and
$n_a,n_E,n_\pi\ge128\log(8/\delta)$, then $2t_p<\gamma$ and
$t_a,t_E,t_\pi\le1/16$. On the same event the test selects the true
singleton, and $b<3/16\le|\mu_s|$ implies $-s d=|d|>0$.
Since $\mathcal E_s(d)=d(\mu_s+s/2)$ and
$d(d-\mu_s)\ge-|d|b$, we obtain
\[
 m\ \ge\ |d|(1/2-2b-2b_v)\ \ge\ (9/64)|d|>0 .
\]
These budgets suffice for acceptance on the first attempt with
probability at least $1-\delta$ at this anchor; they are not necessary
sample sizes. If the label interval contains $1/2$, both
rewards remain and no nonzero step benefits both; $d=0$ also forces
abstention. The stated costs are label requests, $n_a+n_E$ teacher
trajectories, $n_\pi$ student trajectories and bounded arithmetic per
trajectory, not costs of approaching a stationary point. A
same-information direct comparator can reuse the same labels and evaluate
$J'_s=s/2$ exactly by summing the four known paths. To choose its own
step it needs no head, actor batch or holdout. To check the same realized
stochastic proposal it needs that $d$ but no additional holdout. This example establishes
availability in one noisy case, not an efficiency advantage.

\clearpage
\section{What survives a change of rows, reward timing, or critic objective?}
\label{r42-bridge}
The main text moves from a failed critic diagnostic to a construction of
moments and then to a student step. The remaining appendices answer narrower
questions about using those moments. This appendix treats the rows on which
a moment is defined and a positive-ridge example. Appendix~\ref{r42-fit}
asks how accurately the derivative of a particular fit can be determined.
Appendix~\ref{r42-rew} asks which components of the update are identified
by comparisons; Appendix~\ref{r42-on} asks what repeated updates certified
in that way can guarantee. The last two concern one fixed but hidden task,
not the worst gap over a known family in Section~\ref{sec:minmax}.

\subsection{A value diagnostic on occupied rows}
For a candidate terminal task $y$ and any zero-boundary critic $f$, let
$e=B_\pi f-y$. This is a signed array on \emph{all} rows, not a new
member of the terminal reward family. Equation~\eqref{eq:telescope}
already identifies the value error as $\nu^\top e$. It therefore matters
where an approximation errs. With $m_h=(q_h^E+q_h^\pi)/2$, write
$\|e\|_{m,2}^2=\sum_h\sum_{s,a}m_h(s,a)e_h(s,a)^2$
(the sum over time is not averaged).
\begin{lemma}[Two sharp value bounds]\label{r42-bridge-norm}
For any such critic,
\begin{align*}
 |M(\pi,f)-\Delta_y|
 &\le 2\sum_h\TV(q_h^E,q_h^\pi)\|e_h\|_\infty,\\
 |M(\pi,f)-\Delta_y|
 &\le \sqrt{V_\pi}\|e\|_{m,2},\qquad
 V_\pi=\sum_{h,s,a:m_h(s,a)>0}
            \frac{(q_h^E(s,a)-q_h^\pi(s,a))^2}{m_h(s,a)}\le 4H .
\end{align*}
\end{lemma}
\begin{proof}
Use the absolute row sum of $\nu_h$ for the first bound and
Cauchy--Schwarz with weights $m_h$ for the second. On a row with
$m_h>0$, $|\nu_h|\le 2m_h$, hence $\nu_h^2/m_h\le4m_h$. Rows of
zero mixture mass contribute nothing. For sharpness, take one prompt
and two deterministic paths that separate at the first action.
Give their occupied rows residuals $+1$ and $-1$, respectively.
Both right sides and the absolute error are $2H$, with $V_\pi=4H$.
Such a residual is possible for a general critic: solve
$B_\pi f=y+e$ by backward recursion. This example establishes sharpness
for value evaluation, not a claim about a ridge best response.
\end{proof}

The zero terminal boundary is essential. With one decision, take
$E(1)=1$, $\pi(1)=1/2$ and $f_0=y=0$. If one instead subtracts
a terminal continuation $f_1(a_0)=a_0$, then $B_\pi f=-a_0$
and $\nu^\top(B_\pi f-y)=-1/2$, although the moment and the gap
are both zero. The omitted boundary difference is $1/2$.

Two differentiation errors cannot be diagnosed by these inequalities.
First, even a uniformly small residual of a general differentiable critic
can vary rapidly. For $H=1$, $y=0$, $E(1)=1$, $\pi_\theta(1)=\sigma(\theta)$,
and $f_\theta(1)=\varepsilon\sin(\theta/\varepsilon^2)$, $f_\theta(0)=0$,
we have $\|e\|_\infty\le\varepsilon$ while
$\partial_\theta(M-\Delta_y)|_{\theta=0}=1/(2\varepsilon)$.
Second, even an \emph{exact} critic has a path derivative.
Differentiating $B_\pi Q=y$ gives
$B_\pi Q_u=-(\partial_u B_\pi)Q$, with a unique zero-terminal
solution. For the binary tree of Figure~\ref{fig:anchor},
$Q_0=a_0(1-p)$ and $Q_1=a_0(1-a_1)$. The exact moment
$(1-p)^2+p$ has derivative $2p-1$ in the probability coordinate $p$.
Freezing the current $Q$ changes it to $p$: the two moment terms then
have derivatives $-(1-p)$ and $1$. Neither calculation explains away
Theorem~\ref{thm:rotation}, in which the fitted path was differentiated
correctly.

\subsection{Early EOS: the reward and the denominator}
\label{r42-bridge-eos}
Suppose a compact trajectory contains $L\in\{1,\dots,H\}$ real actions,
including its first EOS when present. It receives a specified payoff
$R\in[0,1]$ on the last real action, with no continuation there.
Assume the same prompts, action semantics, stopping rule and truncation
at $H$ for both policies. The completed response determines $R$ with
no explicit actor dependence.

\begin{lemma}[Compact and padded moments for a specified task]
In the padded tree keep the completed response, append forced actions
until the horizon, and pay $R$ at time $H-1$ only. Preserve the active
critic and put the value $R$ on every virtual action, with boundary
zero at $H$. Returns, gaps and teacher-prefix moments agree in the two
trees. Their total derivatives agree wherever the paths are differentiable.
Active Bellman residuals agree and the virtual residuals are zero.
\end{lemma}
\begin{proof}
Couple the prompts and real actions path by path under each policy. Each
path receives exactly $R$; every virtual action has the same probability
one for teacher and student, hence contributes no moment. This is an
identity of functions of the actor, not merely of values at one actor.
Before stopping the two recursions agree. At early EOS the compact
residual is $f-R$; on the padded tree it is also $f-R$ by continuation
to the first virtual action. Virtual rows before the last subtract the
same $R$ in continuation; the last row subtracts the actual payment.
If $L=H$ there is no change to make.
\end{proof}
Thus the time-averaged squared residual on $n$ completed paths is
$(nH)^{-1}\sum_i\sum_{h<L_i}e_{ih}^2$. Dividing
each path's sum by $L_i$ weights paths differently. With $H=2$, $L=1$,
$R=1$ and active critic zero, the correct squared statistic is $1/2$;
putting zero on the virtual row would move the residual off the real
stopping action. Equality of the moments does not remove the real EOS
score. Nor does it make the reward-specific extension a homogeneous
linear head: fitting a new homogeneous critic on padded data is a
different optimization problem.

\subsection{How row weights move the ridge sign boundary}
\label{r42-ridge-threshold}
Appendix~\ref{sec:rotation} fixes the weights in order to match the two
regularized Gram matrices. Drop that requirement, but keep the same
binary tree, features, Euclidean logit step and normalized ridge penalty.
The fitted directions have an explicit finite-step interpretation for
\emph{every} positive row law $D$. Denote the weights on root action $1$
and terminal action pair $10$ by $c_0$ and $c_1$. The remaining rows
can have any positive masses summing to $1-c_0-c_1$; the two displayed
weights are not normalized a second time.

\begin{proposition}[Weight-dependent threshold and finite return gain]
\label{r42-bridge-ridge}
At $p_0=1/4$, put $W=c_1/(c_1+\lambda)$ with $\lambda>0$.
The one-column fit $\psi^1$ and the two-column fit $(\psi^1,\psi^2)$
have the same current critic. Their gradients with respect to the logit
are, respectively,
\[
 d_-=\frac{3W}{64},\qquad
 d_+=\frac{3W}{64}\frac{\lambda-2c_0}{c_0+\lambda}.
\]
The control $(\psi^1,\psi^0)$ also has gradient $d_-$. Any finite
positive step with $d_-$ lowers return. With $d_+$ the direction is
beneficial to first order precisely for $0<\lambda<2c_0$; in that
case the finite step strictly raises return precisely for
$0<\eta<2\log(3)/|d_+|$. At $\lambda=2c_0$ there is no displacement;
above the threshold every finite positive step lowers return.
\end{proposition}
\begin{proof}
Writing $t=p-p_0$, the only nonzero rows of the two-column Bellman
design are $(t,1)$ and $(1,0)$ in the indicated order; their targets
are zero and one. The normal equations are
\[
 \begin{pmatrix}c_1+c_0t^2+\lambda&c_0t\\c_0t&c_0+\lambda\end{pmatrix}w
 =\binom{c_1}{0}.
\]
At the anchor $w=(W,0)$ and, with $p'=3/16$,
$w'_1=0$, $w'_2=-c_0p'W/(c_0+\lambda)$.
The two feature moments are $(1-p)(1-p_0)+p$ and $1-p$.
Differentiating their product with the head gives $d_+$; removing the
second column leaves $d_-$ since the first coefficient has derivative
zero at the anchor. The control column has Bellman support on terminal
rows $00,01$ only, disjoint from the first design and the target for
all $p$, so its coefficient is always zero.
Finally $J=p(1-p)$ rises above $J(p_0)$ exactly for
$p_0<p<1-p_0$. The initial logit is $-\log3$ and the upper endpoint
has logit $\log3$, giving the interval stated above. The shorter step
$\eta=\log(3)/|d_+|$ reaches the maximum at $p=1/2$.
\end{proof}
The two Grams need not agree for arbitrary $D$. Nor is $2c_0$ a
representation-invariant threshold: rescaling every feature by $s\ne0$
at fixed ridge replaces $\lambda$ by $\lambda/s^2$ in the old coordinates.
This is an instance with a specified repair, not a procedure for finding
one in an arbitrary student.

\subsection{Changing the critic objective is not solving it more accurately}
\label{r42-bridge-game}
There is a distinct bias even if numerical error is zero. For one
step let $p_E,p_\theta$ be policy vectors, let $r$ be the supplied
reward, and let $D$ be fixed positive diagonal. An unrestricted critic
maximizing $(p_E-p_\theta)^\top f-\beta\|f-r\|_D^2/2$, $\beta>0$,
has $f^*=r+\beta^{-1}D^{-1}(p_E-p_\theta)$. Completing the square
gives the optimized scalar
\[
 (p_E-p_\theta)^\top r+
 \frac{1}{2\beta}\|p_E-p_\theta\|_{D^{-1}}^2 .
\]
The derivative of the moment \emph{holding this best response fixed}
is the derivative of this penalized optimum, not in general the
derivative of the first term. In Box~2 the fit does not maximize the
outer objective at all, so an envelope argument cannot remove its
head derivative. Neither statement determines the derivative path used
by the original two-critic neural software.

For a two-head scalar $m_\theta^\top(w_S-w_E)$ with $w_E$ fixed and
$Gw_S=b$, differentiating the linear system gives the derivative
$m_u^\top(w_S-w_E)+m_\theta^\top G^{-1}(b_u-G_u w_S)$ along $u$
when $G$ is invertible. This identity specifies the derivative of that
scalar; it says nothing about alignment with a hidden reward.

\section{What a computed fitted derivative certifies}\label{r42-fit}
The construction in Theorem~\ref{thm:jet-columns} chooses columns for a
specified set of directions. Here the columns are \emph{given} and a
particular reward is fixed. We ask how a fitted direction can be
checked when the Bellman fit is imperfect, some rows are unobserved,
or the head and its derivative are computed only approximately. These
are three different sources of error.

\subsection{From fitting rows to a task derivative}
\label{r42-fit-coverage}
Write $y$ for the immediate reward array of the fixed task, zero off
the terminal rows. As in Box~2, $X=B_{\pi_\theta}\Psi$ is defined on
\emph{all} rows, $\Psi$ is a fixed feature matrix, and $U=M(\pi_\theta,\Psi w)$.
In this appendix only, the diagonal probability matrix $D$ used for
fitting may have zero entries; all identities between row arrays below
refer to their specified values, not just to $D$-equivalence classes.
Assume a finite tree, a $C^1$ actor on an open neighborhood, and a fixed
teacher. Let $\chi$ be a fixed row probability dominating the signed
occupancy $\nu=q^E-q^\pi$ throughout that neighborhood. Write
$t_i=\nu_i/\chi_i$ on its support and set $t_i=0$ elsewhere; thus
$t$ here is a density relative to $\chi$, not necessarily to $D$.
Put $C=\|t\|_\chi$, $S=\sup_{\|u\|=1}\|\partial_u t\|_\chi$.
Off the support of $\chi$ both $\nu$ and its derivative are zero;
domination only at an isolated point would not imply this.

Let $X^*=X^\top D$, $G=X^*X+\lambda I$, $w=G^{-1}X^*y$,
$e=Xw-y$, and $X_u=\partial_u X$. Quantities $D,\Psi,y,\lambda$
are fixed in the derivative. For positive ridge the inverse exists
even if $X$ has deficient rank. Suppose a finite $\Gamma$ satisfies
$\|z\|_\chi\le\Gamma\|z\|_D$ on a linear space containing $e$ and
every $\partial_u e$ at the actor. This is a substantive coverage
condition: for a matrix $V$ spanning that space it is equivalent to
\[
 V^\top\diag(\chi)V\preceq\Gamma^2 V^\top D V .
\]
Indeed these are exactly the squared inequalities on $z=Vh$ for all
$h$. Observing only one of two actions cannot bound the indicator of
the other when $\chi$ charges it. Adding $\lambda I$ to a \emph{head}
Gram matrix does not change this fact. For full-support $D$, the crude
choice $\max_i\sqrt{\chi_i/D_i}$ always works.

\begin{proposition}[A structural radius from the normal equations]
\label{r42-fit-normal}
For $\lambda>0$ and any actor direction $u$, choose any comparison
head $h_u$ and put $z_u=Xh_u+X_u w$. Then
\begin{equation}
 \partial_u e=(I-XG^{-1}X^*)z_u-XG^{-1}X_u^* e
                         -\lambda XG^{-1}h_u .             \label{r42-fit-tangent}
\end{equation}
Measure row vectors in $L^2(D)$ and head vectors in the Euclidean norm.
Suppose each unit $u$ admits a head with $\|h_u\|\le T_0$ and
$\|z_u\|_D\le\tau$. Assume also $\|X_u\|_{\rm op}\le D_1$ for every
such $u$. Write $\varepsilon_S=\|e\|_D$ and
$k_\lambda=\|XG^{-1}\|_{\rm op}$. The exact fitted gradient obeys
\begin{equation}
 \|\nabla U-\nabla\Delta\|
 \le \varepsilon_B
 :=\Gamma\big\{S\varepsilon_S+
       C(\tau+k_\lambda D_1\varepsilon_S+\lambda k_\lambda T_0)\big\}.
 \label{r42-fit-struct}
\end{equation}
The choice of comparison head need not vary differentiably with $u$.
\end{proposition}
\begin{proof}
Differentiate $X^*e+\lambda w=0$. The result is
$Gw_u=-X_u^*e-X^*X_u w$; substitute in $e_u=X_u w+Xw_u$.
Since $(I-XG^{-1}X^*)X=\lambda XG^{-1}$, adding and subtracting
$Xh_u$ gives \eqref{r42-fit-tangent}. In $L^2(D)$, the singular
values $\sigma$ of $D^{1/2}X$ show that $I-XG^{-1}X^*$ is a
contraction and that
$k_\lambda=\max_{\sigma>0}\sigma/(\sigma^2+\lambda)
\le1/(2\sqrt{\lambda})$ (zero for an empty maximum).
If the whitened design has full column rank and smallest singular value
at least $\alpha>0$, then $k_\lambda\le1/\alpha$ as well.
Take norms in \eqref{r42-fit-tangent}, then apply coverage to $e,e_u$.
Equation~\eqref{eq:body-bridge} reads
\[
 \partial_u(U-\Delta)
   =\langle\partial_u t,e\rangle_\chi+\langle t,\partial_u e\rangle_\chi .
\]
Cauchy--Schwarz in each pairing and the supremum over unit directions
give \eqref{r42-fit-struct}. The identities hold on the full arrays;
the intermediate contraction uses only the supported fitting rows.
\end{proof}
If the population residual and its derivative norms are known or
certified, the same pairings give an alternative upper bound:
\[
 S\|e\|_\chi+C\sup_{\|u\|=1}\|\partial_u e\|_\chi .
\]
The Hilbert--Schmidt norm of
the residual Jacobian can replace its operator norm, often more
conservatively. This bound and $\varepsilon_B$ bound the \emph{same}
structural error. One can take the smaller valid bound: a bound
involving a Hilbert--Schmidt norm need not itself be below
$\varepsilon_B$. Few sampled directions do not certify either
all-direction Jacobian bound.

For instance, suppose $\chi(h,s,a)=q_h^b(s,a)/H$ and, in a
neighborhood, $q_h^E,q_h^\pi\le W q_h^b$ on \emph{state--action}
rows. If positive student actions have scores bounded by $K_s$ and
the active support is fixed, then
$C\le2HW$ and $S\le H^2WK_s$. Indeed the derivative of a
student prefix--action probability multiplies it by the sum of at
most $H$ action scores; divide by $\chi$ and use that $\chi$ has
mass one. The bounds are sufficient, not horizon-sharp. They do not
give $\Gamma$ for an unrelated fitting law.

\paragraph{What interpolation buys.}
At zero ridge, assume separately a full-support $D$, locally full
column rank, and $e=0$ at the current actor. The calculation already
used in Proposition~\ref{prop:rank-one} gives
$e_u=(I-P_X)X_u w$, where $P_X=X(X^*X)^{-1}X^*$.
Consequently for this task the two full gradients agree \emph{if and
only if} $\nu^\top(I-P_X)X_u w=0$ for every $u$. Containment of every
raw tangent $X_u w$ in the column space is sufficient, not necessary:
the occupancy pairing may annihilate a nonzero missed tangent. For
example, take the teacher equal to the student at the anchor but
hold that teacher fixed nearby. Then $\nu=0$ at the anchor, so
interpolation suffices there without imposing any closure. In
contrast, with positive ridge the exact normal equations and
$\|e\|_D=0$ force $w=0$ and $y=0$ on fitting rows; a nontrivial
positive-ridge task need not and typically does not interpolate.

\subsection{Which changes in the head count?}\label{r42-fit-path}
For the structural calculations, $D,\Psi,y,\lambda$ may be chosen
from earlier information and refreshed \emph{between} attempts. That
does not differentiate the refresh rule. If, instead, they are
declared to vary smoothly \emph{within} the path whose derivative is
returned, differentiate $X^\top D e+\lambda w=0$ before taking norms:
\begin{align*}
 Gw_u&=-X_u^\top D e-X^\top D_u e-X^\top D(X_u w-y_u)-\lambda_u w,\\
 X_u&=(\partial_u B_{\pi_\theta})\Psi+B_{\pi_\theta}\Psi_u .
\end{align*}
This identity assumes an invertible $G$ in the neighborhood.
The outer scalar must also be differentiated on that same path.
The fixed-object bound \eqref{r42-fit-struct} does not pay for the
new terms; changing the task itself also changes its reference gap.

Another distinction matters even with the fitting objects fixed. Let
$w_m(\theta)$ be the actual output of a differentiable $m$-iteration
solver, with a declared initial state, fixed data and random seed.
This need not be linear in the reward. Put $c=X^*y$,
$R_m=Gw_m-c=G(w_m-w)$ and $e_m=Xw_m-y$. Differentiating the
\emph{actual} graph gives
\begin{align*}
 G(w_m)_u&=-X_u^*e_m-X^*X_u w_m+(R_m)_u,\\
 (w_m-w)_u&=G^{-1}\{(R_m)_u-G_uG^{-1}R_m\}.
\end{align*}
These identities follow by the product rule, not a convergence
assumption. Even $R_m=0$ at the current point does not imply
$(R_m)_u=0$. If the certificate targets the finite solver, use
$\nabla M(\pi_\theta,\Psi w_m)$ for its actor term and the structural
error of $e_m$ for its task term. If it targets the exact minimizer,
bound the derivative transfer instead. An adaptive stop that changes
the iteration count may not define a differentiable map at the
switch \citep{domke2012generic}. A fresh readout of an empirical fit
does not turn its normal equations into population ones.

\subsection{What shrinking ridge can recover at one actor}
\label{r42-fit-ridge}
Equation~\eqref{eq:ridge-price} already bounds the ridge perturbation
of the full-support occupancy readout. The following head-space
form is useful when $D$ may omit rows and when numerical precision
will also be charged. It concerns a \emph{fixed} task, fitting law
and actor, not a sequence of improving representations.

Write $N=X^\top D X$, $c=X^\top D y$ and assume $N\succeq m_0 I$
at the current actor for a supplied $m_0>0$. For
$\lambda\ge0$ fixed during differentiation let
$w_\lambda=(N+\lambda I)^{-1}c$ and
$U_\lambda=\alpha^\top w_\lambda+\ell$, with $C^1$, ridge-independent
$\alpha,\ell$. For the teacher-prefix readout take $\ell=0$ and
let $\alpha_i$ be the teacher-prefix moment of the $i$th feature.
Let $A_0,A_1,W_0,W_1,N_1$ bound respectively $\|\alpha\|$,
$\|D_\theta\alpha\|_{\rm op}$, $\|w_0\|$,
$\|D_\theta w_0\|_{\rm op}$ and
$\sup_{\|u\|=1}\|N_u\|_{\rm op}$ at this actor. Then, writing
$b_\lambda=\|\nabla U_\lambda-\nabla\Delta\|$, one has
\begin{equation}
 |b_\lambda-b_0|\le\|\nabla U_\lambda-\nabla U_0\|
 \le\lambda C_0,\qquad
 C_0=\frac{A_1W_0+A_0W_1}{m_0}+
                     \frac{A_0N_1 W_0}{m_0^2}.           \label{r42-fit-limit}
\end{equation}
Indeed, positivity persists locally. For $S_\lambda=(N+\lambda I)^{-1}$,
$w_\lambda-w_0=-\lambda S_\lambda w_0$ and
$(S_\lambda)_u=-S_\lambda N_u S_\lambda$. Apply the product rule
to $-\lambda\alpha^\top S_\lambda w_0$, use
$\|S_\lambda\|\le1/m_0$, and take the supremum over unit directions;
the reverse triangle inequality gives the first inequality.
Thus shrinking ridge removes the structural error in the limit
\emph{exactly when} $b_0=0$. A nonzero limit does not rule out
cancellation at a particular positive ridge.

\paragraph{A sufficient condition with missing fitting rows.}
One checkable implication uses \emph{supplied} Bellman-invariant
features. In time blocks set $\Psi=\diag(V_0,\ldots,V_{H-1})$,
where the $V_h$ are the fixed critic features, not the terminal task map.
Suppose the immediate reward in block $h$ equals $V_h\beta_h$ on
every legal row (with $\beta_h=0$ before the terminal block). Suppose
the student continuation operator $P_h(\vartheta)$ from $h+1$ to
$h$ satisfies, on an open neighborhood and on all rows,
\[
 P_h(\vartheta)V_{h+1}=V_h T_h(\vartheta)
 \quad(0\le h<H-1)
\]
with supplied $C^1$ matrices $T_h$. Put $s_{H-1}=\beta_{H-1}$ and
$s_h=\beta_h+T_hs_{h+1}$ backwards. Then $Q_h^{\pi_\vartheta}=V_hs_h$
by substitution and the zero boundary. Hence $X_\vartheta s=y$
even on unobserved rows. Locally positive definite $N$ gives the
unique unregularized solution $w_0=s$, so the residual is the zero
array on a neighborhood and $b_0=0$ for the teacher-prefix moment.
It follows from \eqref{r42-fit-limit} that $b_\lambda\le\lambda C_0$.
An identity at a single actor cannot be differentiated to establish
this premise. The same supplied operators also allow one to
differentiate the backward recursion directly; there is no
efficiency advantage implicit in this sufficient condition.

\subsection{Finite precision: certify two linear systems, not one}
\label{r42-fit-precision}
Now fix the ridge as well. The structural error is that of the
\emph{exact} fitted scalar $U=\alpha^\top w+\ell$. How close is the
vector actually returned by a solver to $\nabla U$?

\begin{lemma}[Head and derivative residuals]\label{r42-fit-solve}
Let $Gw=c$ with $G\succeq\mu I$, $\mu>0$, and differentiable inputs
at the current actor. Write $Z=D_\theta w$, $A=D_\theta\alpha$, and
let $\widetilde w,\widetilde Z$ be arbitrary approximations. Define
\[
 R_0=G\widetilde w-c,\qquad
 R_1[u]=G\widetilde Z u-c_u+G_u\widetilde w .
\]
Suppose $\|R_0\|\le e_0$, $\|R_1\|_{\rm op}\le e_1$,
$\sup_{\|u\|=1}\|G_u\|_{\rm op}\le N_1$, $\|\alpha\|\le A_0$
and $\|A\|_{\rm op}\le A_1$. For the exact assembly
$d_{\rm ass}=A^\top\widetilde w+\widetilde Z^\top\alpha+\nabla\ell$,
\begin{align*}
 \|\widetilde w-w\|&\le e_0/\mu,\\
 \|\widetilde Z-Z\|_{\rm op}&\le e_1/\mu+N_1 e_0/\mu^2,\\
 \|d_{\rm ass}-\nabla U\|&\le
   (A_1/\mu+A_0 N_1/\mu^2)e_0+(A_0/\mu)e_1=:s_{\rm solve}.
\end{align*}
\end{lemma}
\begin{proof}
Let $h=\widetilde w-w$ and $V=\widetilde Z-Z$. Differentiation of
$Gw=c$ gives $GZu=c_u-G_u w$. Thus $Gh=R_0$ and
$GVu=R_1[u]-G_u h$. Apply $\|G^{-1}\|_{\rm op}\le1/\mu$ twice
and use $d_{\rm ass}-\nabla U=A^\top h+V^\top\alpha$.
\end{proof}
If every column of $R_1$ has a certified norm bound $r_j$, then
$e_1=(\sum_j r_j^2)^{1/2}$ suffices by the Frobenius bound.
Certifying a single Jacobian--vector product instead addresses only
that direction, not the norm radius of the full actor.

\paragraph{Residuals of the true inputs.}
Suppose rounded $G,c,D_\theta c,D_\theta G$ have certified errors
$\delta_G,\delta_c,\delta_{Dc},\delta_{DG}$ in their induced norms.
Let $\widehat R_0,\widehat R_1$ be the residuals evaluated with the
rounded operands in exact arithmetic. Each $\operatorname{up}$ below
encloses the norm of that residual, including arithmetic errors in
forming the residual itself as well as in computing its norm.
Adding and subtracting the true operands gives
\begin{align*}
 e_0&=\operatorname{up}(\|\widehat R_0\|)+\delta_G\|\widetilde w\|+\delta_c,\\
 e_1&=\operatorname{up}(\|\widehat R_1\|_{\rm op})+
       \delta_G\|\widetilde Z\|_{\rm op}+\delta_{Dc}+
       \delta_{DG}\|\widetilde w\|.
\end{align*}
Use certified upper enclosures in every product and sum as well.
If $A,\alpha,\nabla\ell$ have errors $\delta_A,\delta_\alpha,\delta_\ell$
and the final arithmetic error is at most $\delta_{\rm out}$, the
actual returned $d$ satisfies
\[
 \|d-\nabla U\|\le s_{\rm solve}+s_{\rm ass},\qquad
 s_{\rm ass}=\delta_A\|\widetilde w\|+
       \delta_\alpha\|\widetilde Z\|_{\rm op}+\delta_\ell+\delta_{\rm out}.
\]
For an empirical readout this certifies the numerical gradient of the
empirical scalar only. Its error as an estimate of the population
gradient is an additional cost.

\paragraph{A conditional finite local calibration.}
Suppose $b_0=0$ is certified, for example by the supplied neighborhood
identities above. In addition to $m_0>0$, suppose finite upper bounds
on the constants in \eqref{r42-fit-limit} are certified. For any
positive rational $\xi$, choose rational
$0<\lambda\le\xi/[2(\overline C_0+1)]$ for a certified
$\overline C_0\ge C_0$. Use $\mu=m_0$ in Lemma~\ref{r42-fit-solve};
$G_u=N_u$ because ridge is fixed. Set
$k_0=A_1/m_0+A_0N_1/m_0^2$, $k_1=A_0/m_0$, using certified
upper bounds. If $e_0,e_1<\xi/[4(k_0+k_1+1)]$ and
$s_{\rm ass}<\xi/4$, then
\[
 b_\lambda+s_{\rm solve}+s_{\rm ass}<\xi .
\]
The tests can terminate at this actor \emph{provided} finite row
and parameter indices are known, the inputs and all their derivatives
admit terminating procedures for arbitrarily tight certified rational
enclosures, and arbitrary precision with controlled rounding is
available. Refine the input enclosures and solve rational approximations
to the head and each derivative column. Eventually the approximate
system is nonsingular; continuity of inversion gives convergence of
both returned matrices to their targets. The residual and final
assembly enclosures can therefore be made smaller than the strict
positive thresholds in finitely many refinements. Smoothness alone
does not supply effective derivative access. This is a pointwise
numerical and structural assertion, not a uniform bit, time, actor
trajectory, or preference-label bound. Neither a changing actor nor
a missing direction of reward information is repaired by more
arithmetic at the current actor.

\section{What do comparisons identify about a student update?}
\label{r42-rew}
For one unknown task, Section~\ref{sec:online} asks how much of the
uncertainty about the reward lies along the proposed step. We give two
ways of obtaining such information from comparisons, then show why the
same observations need not determine the whole gradient.

\subsection{Two confidence guarantees for different query designs}
\label{r42-rew-design}
Fix a nonempty compact class $\Theta\subset\RR^k$, $k\ge1$, containing
the true parameter $v_\star$. Write $r_v(\tau)=v^\top\phi(\tau)$ for
the reward on a complete response (including its prompt). Assume
$0\le r_v\le1$ on all legal responses, $\|v\|\le B$ and
$\|\phi\|\le L_\phi$. The class and features are fixed before the
analyzed data. At query $s$ orient the response pair before seeing the
label, and set $z_s=\phi(\tau_s^0)-\phi(\tau_s^1)$. The pre-label
history $\mathcal G_s$ includes the entire earlier transcript, the
current pair and any random choices made before this label. Require
\[
 Y_s\mid\mathcal G_s\sim{\rm Bernoulli}(p_s(v_\star)),\qquad
 p_s(v)=\sigma(v^\top z_s),\qquad \sigma(x)=(1+\exp(-x))^{-1}.
\]
These are fresh Bradley--Terry labels at temperature one. Automatically
declaring the teacher the winner does not meet this condition (the
probability of a first-response win on identical responses must be
$1/2$). Reordering by the winner, discarding ties without modeling
the selection, or counting a copied label again does not establish
the stipulated law.

With $P_v(\cdot\mid z)$ the Bernoulli mass function, put
\[
 \ell_n(v)=\sum_{s=1}^n\log P_v(Y_s\mid z_s),\qquad
 C_n=\{v\in\Theta:\ell_n(v)\ge\max_{\Theta}\ell_n-b_n\},
 \qquad C_0=\Theta .
\]
The slack $b_n$ is on the \emph{sum} scale; for a mean log likelihood
use $b_n/n$. Write $\|u\|_M=(u^\top M u)^{1/2}$ and
$\kappa=2+\exp(1)+\exp(-1)$.

\begin{proposition}[Population and empirical comparison radii]
\label{r42-rew-radii}
Let $0<\delta<1$ and set $e_n=\kappa\sqrt{3b_n/n}$ for $n\ge1$.
\begin{enumerate}
\item For a predetermined $n$ and iid observations with design law $Q$
for the pair, use $M=\EE_Q[zz^\top]$ and
$b_n=k\log(1+4BL_\phi n)+\log(3/\delta)+1$. With probability at least
$1-\delta$, $v_\star\in C_n$ and
$\sup_{v\in C_n}\|v-v_\star\|_M\le e_n$.
\item For the adaptive query law above, put
$M_n=n^{-1}\sum_{s\le n}z_sz_s^\top$ and
$b_n=k\log(1+4BL_\phi n)+\log(2n(n+1)/\delta)+1$.
With probability at least $1-\delta$, at every finite label count
$n\ge1$, $v_\star\in C_n$ and
$\sup_{v\in C_n}\|v-v_\star\|_{M_n}\le e_n$.
\end{enumerate}
These are truth-centered radii. The distance between two arbitrary
members of $C_n$ in the corresponding seminorm is at most $2e_n$.
For a finite menu of $N$ candidates the constant slack
$b_n=\log(N/\delta)$ suffices for simultaneous \emph{inclusion} at all
finite counts under adaptive queries, without any separation assumption.
Inclusion alone gives no contraction.
\end{proposition}
\begin{proof}
Let $\Lambda_n(v)=\ell_n(v)-\ell_n(v_\star)$ and let
$a_v(z)=\sum_y\sqrt{P_{v_\star}(y\mid z)P_v(y\mid z)}$ be the
affinity. For fixed $v$, $\exp\Lambda_n(v)$ is a mean-one nonnegative
martingale: the next factor has conditional mean one given
$\mathcal G_s$, hence given the previous post-label history. Ville's
inequality and a union over $N$ candidates prove the finite-menu claim.
The square root of that factor has conditional mean $a_v(z_s)>0$.
Consequently $\exp\{\Lambda_n(v)/2+H_n(v)\}$ is also a mean-one
martingale for $H_n(v)=\sum_{s\le n}-\log a_v(z_s)$. In the iid case,
independence instead gives a mean-one variable with
$H_n(v)=-n\log\EE_Q a_v(z)$. This distinction is what gives a
population, rather than an observed-design, bound in the first claim.

For $BL_\phi>0$ take an internal Euclidean net of $\Theta$ of radius
$(2L_\phi n)^{-1}$. Disjoint balls of half that radius around a maximal
separated subset give cardinality at most $(1+4BL_\phi n)^k$; convexity
is unnecessary. Markov's inequality and a union over both variables and
the net bound their logs above by $b_n-1$, with failure probability at
most $2\delta/3$ in the first case and $\delta/[n(n+1)]$ in the second.
A single log mass changes by at most $2L_\phi\|v-v'\|$, since its
logit derivative is $Y_s-p_s(v)$. The square-root likelihood thus
changes by a factor between $\exp(-L_\phi\|v-v'\|)$ and
$\exp(L_\phi\|v-v'\|)$; this multiplicative bound survives the sum
over labels and expectation over $Q$. Moving from a net point therefore
adds at most one to each log bound. In the second case the failures
sum to at most $\delta$ over all $n$. On the resulting event
$\Lambda_n(v)\le b_n$ for all $v$, giving inclusion; a member of $C_n$
has $\Lambda_n(v)\ge-b_n$, so $H_n(v)\le3b_n/2$.

All pair logits lie in $[-1,1]$, where $\sigma'\ge1/\kappa$.
For the two Bernoulli laws, Cauchy--Schwarz on their square roots gives
$|p-p_\star|^2\le1-a_v^2\le2(1-a_v)$. Thus
$[(v-v_\star)^\top z]^2\le2\kappa^2(1-a_v(z))$. Either take
$Q$-expectations and use $1-\EE_Q a_v\le-\log\EE_Q a_v$, or sum over
the observed designs and use $1-a_v\le-\log a_v$ pointwise. Both yield
the claimed radius. The triangle inequality gives the diameter.
If $B=0$ or $L_\phi=0$, inclusion is deterministic and the relevant
parameter differences have zero seminorm. At $n=0$ there is no
shrinking bound.
\end{proof}
The adaptive event permits evaluation at any finite, data-dependent
count, without conditioning on the future designs; it does not supply
a new population matrix or a guarantee at an infinite count. Compactness
and continuity give nonempty compact $C_n$ and likelihood maximizers;
use measurable choices. For example, to measure a maximum of a continuous
random objective on $C_n$, take a fixed countable dense subset of
$\Theta$, impose the relaxed strict threshold
$\ell_n>\max_\Theta\ell_n-b_n-1/j$, and let $j\to\infty$ in its
supremum. Density gives the lower bound and compactness of near-maximizers
gives the reverse inequality. This does not presume that the dense
subset intersects the unrelaxed set densely.

\subsection{Which part of the gradient is observed?}
\label{r42-rew-support}
Let $F_\theta v=\nabla J_v=-T_\theta v$, with $T_\theta$ from
Section~\ref{sec:family}; $F_\theta$ is not the bias matrix $K$.
At a fixed student, center $\hat v\in C$ and proposed descent vector
$d$, put $c=F_\theta^\top d$. The exact reward cost in \eqref{eq:accept} is
\[
 \omega(c)=\max_{v\in C} c^\top(v-\hat v)\ge0 .
\]
For a finite set this is a scan after $c$ is available. If
$d=\operatorname{proj}_S\nabla U_{\hat v}$ and the signed structural
cost $d^\top(\nabla U_{\hat v}-\nabla\Delta_{\hat v})$ is used exactly,
the linear coefficient in \eqref{eq:accept} is precisely
$\min_{v\in C}d^\top(-F_\theta v)$: expand $\|d\|^2=d^\top\nabla
U_{\hat v}$ and subtract the two costs. Thus this decomposition does
not outperform a direct candidate-gradient scan on the same information.
If only $\|\widetilde c-c\|\le\zeta$ is certified,
$\omega(c)\le\omega(\widetilde c)+2B\zeta$.

\begin{proposition}[Directional versus full-gradient uncertainty]
\label{r42-rew-geometry}
For any positive semidefinite $M$ and $e\ge0$, the supremum of
$|c^\top u|$ over $\|u\|_M\le e$ is finite exactly when
$c\in\range M$, and then equals $e\sqrt{c^\top M^\dagger c}$.
The corresponding supremum of $\|F_\theta u\|$ is finite exactly when
$\ker M\subseteq\ker F_\theta$, and then equals
$e\|F_\theta M^{\dagger/2}\|_{\rm op}$.
\end{proposition}
\begin{proof}
A null vector detected by the functional or map can be scaled without
limit. Otherwise both annihilate $\ker M$. Writing $w=M^{1/2}u$ leaves
an ordinary ball of radius $e$ on $\range M$; duality and the largest
singular value give the two suprema. At $e=0$ the feasible set is the
null space itself.
\end{proof}
These equivalences are standard ellipsoid geometry
\citep{boyd2004convex}; comparison design enters through the seminorm
\citep{zhu2023principled}. They do not give necessary conditions for
a restricted task class: the differences $u=v-\hat v$ also obey $\|u\|\le2B$.
If they have $M$-seminorm at most $h$ (in general use $h=2e_n$ in
Proposition~\ref{r42-rew-radii}), write $P_0$ for projection onto
$\ker M$. Splitting into range and null components gives
\begin{align*}
 \omega(c)&\le h\sqrt{c^\top M^\dagger c}+2B\|P_0c\|,\\
 \sup_{v\in C}\|F_\theta(v-\hat v)\|
 &\le h\|F_\theta M^{\dagger/2}\|_{\rm op}+2B\|F_\theta P_0\|_{\rm op}.
\end{align*}
The elementary bound $2B\|c\|$ is also available. For any $\gamma>0$,
Cauchy--Schwarz in the regularized norm gives another alternative:
\[
 \omega(c)\le\sqrt{(h^2+4\gamma B^2)c^\top(M+\gamma I)^{-1}c}.
\]
One may take the smallest bound. All are simultaneous in $c$.
At count zero only the Euclidean bounds are automatic. These estimates
address reward ambiguity, not error in a fitted or sampled gradient.

\subsection{Two positive-ridge instances}
\label{r42-rew-instances}
\paragraph{A direction without a full gradient.}
Let the actions be the negative and positive coordinate vectors on
the $x$ axis followed by those on the $y$ axis. For the features use
$\phi=(1,x,y)$. The student assigns probabilities
\[
 (1/4-\theta_x/2,\;1/4+\theta_x/2,\;1/4-\theta_y/2,\;1/4+\theta_y/2),
 \qquad |\theta_x|,|\theta_y|<1/2 .
\]
The uniform teacher, uniform fitting
weights, critic features $\Psi=\phi$, and anchor $\theta=0$ are fixed.
Use the legal box $v=(1/2,b_x,b_y)$, $|b_x|,|b_y|\le1/2$.
Then $J_v=1/2+b_x\theta_x+b_y\theta_y$ and $F_\theta v=(b_x,b_y)$.
Query only the two $x$ actions in fixed order, so $M=\diag(0,4,0)$.
Write $a=1/4$, and preselect the center $\hat v=(1/2,-a,0)$ if it
belongs to $C_n$, otherwise take a measurable likelihood maximizer.
In any world $v_\star=(1/2,-a,u)$, $|u|\le a$, the preferred center
has exactly the true comparison profile. Truth inclusion therefore
selects this center, without revealing $u$.

At one decision the Bellman design is $\phi$ and its weighted Gram
matrix is $\diag(1,1/2,1/2)$. With $\lambda=1/100$ and
$s=(1+2\lambda)^{-1}$ the center head is
$(1/[2(1+\lambda)],-sa,0)$: there is a nonzero fitting residual.
The exact fitted direction is $d=(b,0)$, $b=sa=25/102>6/25$.
Although $F_\theta$ does not annihilate $\ker M$,
$F_\theta^\top d=(0,b,0)\in\range M$. Take a sufficiently large fixed
label count that $e_n\le1/4$. On the population event, every member
has $|b_x+a|\le e_n/2$ because the true $x$ coefficient is $-a$.
The exact, observable $\omega$ about the selected center is thus at
most $be_n/2$ \emph{in these worlds}. With the signed fitting cost
evaluated at the known center, the linear margin in \eqref{eq:accept}
is at least $b(a-e_n/2)\ge b/8>3/125>1/64$. This uses equality of the
two profiles, not a general member-centered radius $e_n$. Even the
unsigned radius from \eqref{r42-fit-struct} suffices: take $\chi=D$.
Here $\nu=0$, $S=\sqrt2$ from differentiating the four probabilities,
and $\Gamma=1$, so for the displayed head
\[
 \varepsilon_B=\sqrt2\|e\|_D
 \le \frac{\lambda}{\sqrt2(1+\lambda)}+a(1-s)<3/200 .
\]
The resulting conservative margin is at least
$b(b-\varepsilon_B-e_n/2)>3/125$. Curvature is zero, so every
positive legal step improves the true return. The worlds $u=\pm a$
still have different $y$-gradients even with unlimited labels.

\paragraph{A two-decision fitted step with preference uncertainty.}
Take the plus endpoint of Appendix~\ref{sec:rotation}, reward
$r_v=v a_0(1-a_1)$, $v\in[0,1]$, and world $v_\star=1$.
Compare $(1,0)$ with $(0,0)$, giving $M=1$, and prefer center $1$ if
retained (otherwise use a likelihood maximizer). At $p_0=1/4$ the
true return derivative is $g_0=3/32$. For any fixed full-support design
the center's fitted derivative $\mu_\lambda=d_+$ in
Proposition~\ref{r42-bridge-ridge} tends to $-3/32$ as ridge vanishes.
Thus one can fix $\lambda>0$ so small that
$|\mu_\lambda+g_0|\le g_0/8$ and $|\mu_\lambda|\ge3g_0/4$.
The structural bound \eqref{r42-fit-struct} can also be made
at most $g_0/8$: at the anchor the two Bellman columns are $e_5,e_2$,
and their logit derivatives are $p'e_2,0$, respectively. The
comparison head $(0,-p'w_1)$ cancels the positive unit tangent
exactly (negate it for the negative unit tangent). Full rank bounds
$k_\lambda$ as $\lambda\downarrow0$, and $w\to(1,0)$ interpolates
the target in the limit. With $\chi=D$ the remaining factors are
bounded, so the entire structural radius tends to zero.
Use a finite fixed label count with $e_n\le1/8$. On truth inclusion
the center equals one, and on the radius event all retained $v$ satisfy
$|v-1|\le e_n$. Suppose the realized actor error is certified
$|d-\mu_\lambda|\le g_0/8$. The three costs in \eqref{eq:accept}
are each bounded by $g_0|d|/8$: for structure use
$|d(\mu_\lambda+g_0)|$, and for reward use $g_0|d|e_n$.
Since $|d|\ge5g_0/8$, the linear margin is at least
$|d|(|d|-3g_0/8)\ge5g_0^2/32$. With $p=\sigma(\theta)$,
$J_1=p(1-p)$ has
$J_1''=p(1-p)[(1-2p)^2-2p(1-p)]$, so $L=3/8$ is a valid
global bound and sufficiently small legal steps strictly improve.

In both instances summing the teacher and student actions exactly at
each visited teacher state makes the complete actor unit deterministic:
in the first there is only the root, and in the second the teacher path
is fixed. Hence $d=\nabla U_{\hat v}$ can realize the actor budget with
zero conditional variance, \emph{not} zero gradient. The second
instance does not show preferences are necessary for choosing a sign:
all $v>0$ share it and $v=0$ permits no strict gain. The noisy example
in Appendix~\ref{app:validation-example} instead has conflicting
gradients and strictly positive actor variance.

\subsection{No update can recover a missing comparison direction}
\label{r42-rew-obstruction}
Keep the four actions above, allow only $\theta_x=\theta$ to move from
a common initial point and fix $\theta_y=0$. Take two possible rewards
$v_\pm=(1/2,\pm a,0)$, $0<a\le1/2$, but now allow only comparisons
between the two \emph{$y$ actions}. There is no true-reward oracle or
world-specific initial advice. The public teacher, student, feature
map, candidate evaluations, and any randomization conditional on the
observed past follow the same rules in the two worlds.

\begin{proposition}[Exact risk for a restricted query family]
\label{r42-rew-lower}
At any almost surely finite stopping time, the minimax expected
absolute error for estimating the scalar return gradient in these two
worlds is $a$. No legal, possibly randomized update based on this
information can strictly increase expected return in both worlds.
\end{proposition}
\begin{proof}
Both $y$ actions have reward $1/2$ in both worlds, so every allowed
label is a fresh fair coin. Couple the private randomization, public
draws and labels identically. Inductively every finite transcript,
including any fits, student changes, reuse decisions or abstentions,
has the same law. Decomposing by the finite stopping time gives the
same law for the output. But $J_\pm=1/2\pm a\theta$. An estimate with
common output law therefore satisfies
$\EE_+|\hat g-a|+\EE_-|\hat g+a|
=\EE[|\hat g-a|+|\hat g+a|]\ge2a$, and the zero estimate attains
the resulting worst-world bound. A legal random displacement is
bounded; the two expected return changes are $a\,\EE[\theta^+-\theta]$
and its negative.
\end{proof}
The obstruction persists at arbitrary finite budgets because the allowed
queries never distinguish the two tasks. It is not a lower bound against
an observer allowed to compare the $x$ actions or evaluate the true reward.

\section{Repeated student updates for one hidden task: safety and progress}
\label{r42-on}
Suppose one fixed, unknown reward $v_\star$ generates feedback. At a
given student we may know enough to approve a direction without being
able to estimate the true gradient in every direction. What happens if
the student repeatedly uses such approvals? We first keep the directional
test of Section~\ref{sec:online} and account for selection and repeated
attempts. We then change both the information requirement and the update
rule to obtain a stationarity result. Neither rule minimizes the
worst gap over a known family as in Section~\ref{sec:minmax}.

\subsection{What counts as an observation or an attempt?}
Keep the teacher, prompt law, reward features $\Phi$, and candidate class
fixed. Write $J=J_{v_\star}$, $0\le J\le1$, and use the notation of
Section~\ref{sec:family}: $T_\theta v=\nabla\Delta_v(\theta)
=-\nabla J_v(\theta)$. Let $\mathcal C_n$ be a set based on $n$
comparisons for which $v_\star\in\mathcal C_n$ simultaneously at every
finite $n$, except with probability $\delta_p$. Appendix~\ref{r42-rew}
gives examples under a conditional label law for predictably oriented
pairs. A set calibrated only at a fixed sample size does not meet this
condition at an adaptively chosen label count.

Number \emph{attempts} by $i$, not just updates that are taken.
Before attempt $i$'s actor draw, its history $\mathcal H_i$ includes
the student $\theta_i$, the available labels (at a finite count $n_i$),
fitting data, and a finite bank of $k_i\ge1$ candidates. Both $k_i$
and the actor batch size $n_{a,i}\ge1$ are determined by this history.
Each candidate specifies a center $c\in\mathcal C_{n_i}$ and a fitted
scalar $U_c=M(\pi_\theta,f_{c,\theta})$ of Box~2. Its representation,
weights, ridge and target are fixed during differentiation; its head
is \emph{not}. Fitting objects may be replaced between attempts. If
the objects instead move along the differentiated path, their
derivatives must be included as in Appendix~\ref{r42-fit}; changing
the reward features used for past labels would also require a new
likelihood argument.

For instance, one actor observation is a whole fresh teacher trajectory
$\tau$, not an individual prefix. At the frozen bank define
\[
 Z_c(\theta;\tau)=\sum_{h<H}
 \left[f_{c,\theta}(s_h,a_h)-
       \sum_a\pi_\theta(a\mid s_h)f_{c,\theta}(s_h,a)\right],
 \qquad Y_c=\nabla_\theta Z_c(\theta_i;\tau).
\]
Given $\mathcal H_i$, the finite teacher-path law is independent of the
trial argument $\theta$. Hence $\EE[Y_c\mid\mathcal H_i]
=\nabla U_c(\theta_i)$. Both occurrences of the fitted head and the
explicit policy in the action average are differentiated; sampling the
teacher action can alternatively be replaced by its full conditional
average when available. The student action average and the fitted head
derivative still require access or certified approximation. If
$|f|\le F$, $\|\nabla f\|\le F_1$ and
$\sum_a\|\nabla\pi_\theta(a\mid s)\|\le\Gamma$ on the relevant rows
at the anchor for every bank member, a bound for each complete unit is
$G_i=H(2F_1+\Gamma F)$. An observed sample maximum is not a population
certificate.

\paragraph{A radius valid after selecting the output.}
Suppose the $n_{a,i}$ trajectory units are conditionally iid and
$\|Y_c\|\le G_i$ for each candidate, with $G_i$ known before the draw.
The same paths may serve all candidates. Assign predictable failure
budgets $\delta_{a,i}>0$ with $\sum_i\delta_{a,i}\le\delta_a<1$
pathwise. Then, except with probability $\delta_a$, at every attempt
and for every candidate,
\begin{equation}
 \|\bar Y_c-\nabla U_c(\theta_i)\|\le
 e_{a,i}:=\frac{G_i}{\sqrt{n_{a,i}}}
       \left(1+\sqrt{2\log(k_i/\delta_{a,i})}\right).
 \label{r42-on-actor}
\end{equation}
Indeed, conditional on the history, independence of the centered
vectors gives a second moment for the mean error at most $G_i^2/n_{a,i}$.
Its mean norm is at most $G_i/\sqrt{n_{a,i}}$, and replacing one path
changes that norm by at most $2G_i/n_{a,i}$. Bounded differences and
a union bound over the bank give \eqref{r42-on-actor} with conditional
failure probability at most $\delta_{a,i}$ (the zero-bound case is
deterministic). Summing the expectations of these conditional
probabilities costs at most $\delta_a$. This argument does not assume
independence between candidates or between attempts.

After this draw, select a candidate and an actual vector $d$. If
$\|d-\bar Y_c\|\le s_i$ is certified for the selected output, put
$a_i=e_{a,i}+s_i$. Then $\|d-\nabla U_c(\theta_i)\|\le a_i$.
Here $\bar Y_c$ is the \emph{exact} batch derivative. The allowance
$s_i$ covers any solve, assembly or integration error relative to
that derivative; a small loss for an approximate head is not a
certificate for $s_i$. Other required certificates (including
structural, support, curvature, and numerical bounds) must be
deterministic, valid uniformly over the possible selections, or
certify the actual selection, for example by fresh conditional
validation after the direction is frozen. Give such random certificates
conditional failure allowances with pathwise sum at most
$\delta_{\rm aux}$. Write $\mathcal E$ for the intersection of the
label, actor and auxiliary events; then
$\Pr(\mathcal E)\ge1-\delta_p-\delta_a-\delta_{\rm aux}$, with the
sum of budgets less than one. Each subsequent statement is pathwise
on this single event, not conditional on acceptance. A new bank
chosen after seeing an unfavorable batch is a \emph{new attempt};
one cannot repeatedly inspect that batch at the old confidence price.

\subsection{Repeated approval of directions}
At the selected center and vector, take upper bounds
\begin{align*}
 A_B&\ge d^\top(\nabla U_c-\nabla\Delta_c),&
 A_R&\ge\sup_{v\in\mathcal C_{n_i}}d^\top T_{\theta_i}(c-v).
\end{align*}
These are directional costs, not norms. In particular $A_B$ can be
negative. From \eqref{eq:telescope}, for
$e_c=B_\pi f_{c,\theta}-y_c$ its exact signed value is
$(\partial_d\nu)^\top e_c+\nu^\top\partial_d e_c$; the second term
uses the full fitting path. The reward cost is one-sided and centered:
it need not penalize ambiguities orthogonal to the selected task
direction.

\begin{proposition}[Safety at all attempts]\label{r42-on-safe}
Set $m_i=\|d\|^2-a_i\|d\|-A_B-A_R$. Propose a finite
$\eta_i\ge0$ with a legal segment from $\theta_i$ to $\theta_i-\eta_i d$
on which $L_i\ge0$ bounds the Lipschitz constant of the true-return
gradient. Move only if the certified gain
$g_i=\eta_i m_i-L_i\eta_i^2\|d\|^2/2$ is positive; otherwise keep
the student unchanged. An unverified segment is skipped with no gain
credited. On $\mathcal E$, for every finite $N$, including a finite
data-dependent stopping index,
\[
 0\ \le\sum_{\substack{i\le N\\\mathrm{move}}}g_i
 \ \le J(\theta_{N+1})-J(\theta_1)\ \le1 .
\]
\end{proposition}
\begin{proof}
Insert $\nabla U_c$ and $T_{\theta_i}c$ between $d$ and
$T_{\theta_i}v_\star$. The selection-uniform bound on $a_i$, the
two directional bounds and truth inclusion give
$d^\top T_{\theta_i}v_\star\ge m_i$. The ascent slope for $J$ along
$-d$ has precisely this sign. Integrating the gradient on the
certified segment gives gain at least $g_i$. A skipped attempt has
zero actual gain. Sum the inequalities on the same event; since they
hold for every finite prefix they hold at finite stopping indices.
\end{proof}
A positive margin and a sufficiently short legal positive step
give strict improvement. Yet the procedure can reject at every
attempt. Even infinitely many accepted steps do not imply that the
gradient tends to zero: the step scales may keep shrinking. For any
$\gamma>0$, there are
at most $\lfloor1/\gamma\rfloor$ moves with \emph{credited} gain at
least $\gamma$; this is not a bound on attempts or samples.

\subsection{Changing the update rule: a full radius yields progress}
Instead of the two directional costs, now require finite nonnegative
bounds
\begin{equation}
 b_i\ \ge\sup_{\|u\|=1}
  |(\partial_u\nu)^\top e_c+\nu^\top\partial_u e_c|,
 \qquad
 r_i\ \ge\sup_{v\in\mathcal C_{n_i}}\|T_{\theta_i}(v-c)\|.
 \label{r42-on-radius}
\end{equation}
With $q_i=a_i+b_i+r_i$, duality and the triangle inequality give
$\|d-\nabla\Delta_{v_\star}(\theta_i)\|\le q_i$ on $\mathcal E$.
This step uses an absolute bound \emph{in every actor direction};
applying a signed certificate only at $u=d$ cannot establish it.
A local bound from Appendix~\ref{r42-fit} can supply or upper-bound
$b_i$ under its conditions. On an enumerable tree all components
can in principle be checked by table operations for a finite menu.
For example, if $\|T_\theta-\widetilde T\|_{\rm op}\le\zeta$ and
$\|v\|\le B$ for the whole set, maximize
$\|\widetilde T(v-c)\|$ over it (or upper-bound this supremum) and
add $2B\zeta$. A point estimate of the maximum without a bound on
optimization or rounding error is insufficient. Increasing the actor
batch reduces the sampling component of $a_i$, not an irreducible
structural bias $b_i$ or ambiguity in unobserved rewards $r_i$.

\begin{theorem}[Conditional progress for a full-radius rule]\label{r42-on-progress}
Suppose the full radius holds at every execution of the following
rule, with one known $L>0$ bounding the true-return gradient's
Lipschitz constant on every generated segment. Put $D_i=\|d\|$.
When $D_i>q_i$, take the entire step
$\theta_{i+1}=\theta_i-\{(D_i-q_i)/(L D_i)\}d$ and assume that
segment is legal. When $D_i\le q_i$, keep the parameter unchanged.
On $\mathcal E$, write $h_i=(D_i-q_i)_+$. Then
\begin{align}
 J(\theta_{i+1})-J(\theta_i)&\ge h_i^2/(2L),
 &\sum_{i=1}^N h_i^2&\le2L,\nonumber\\[-2pt]
 \frac1N\sum_{i=1}^N\|\nabla J(\theta_i)\|^2
 &\le \frac{4L}{N}+\frac8N\sum_{i=1}^N q_i^2
 &&(N\ge1). \label{r42-on-mean}
\end{align}
Rejection by \emph{this} rule implies $\|\nabla J(\theta_i)\|\le2q_i$.
For an infinite execution, $q_i\to0$ implies $\|\nabla J(\theta_i)\|\to0$;
vanishing mean square radius suffices for vanishing mean square gradient.
\end{theorem}
\begin{proof}
The radius gives $d^\top\nabla\Delta_{v_\star}\ge D_i(D_i-q_i)$.
For $D_i>q_i$, substitute the prescribed step size into the smooth
return lower bound; its linear and quadratic terms are $h_i^2/L$
and $-h_i^2/(2L)$. For $D_i\le q_i$, both the gain and $h_i$ are
zero. Sum the gain and use $0\le J\le1$. Finally
$\|\nabla J\|\le D_i+q_i\le h_i+2q_i$, so its square is at most
$2h_i^2+8q_i^2$. This proves \eqref{r42-on-mean}, also at every
finite stopping index of the rule. Summability forces $h_i\to0$
on an infinite execution, which gives the pointwise conclusion.
\end{proof}

\paragraph{When must refinement finish?}
Fix $\epsilon>0$ and $0<\rho<1$. At a visited parameter, compute a
new certified $(d,q)$, $D=\|d\|$, and apply the tests in order:
\emph{stop} if $D+q\le\epsilon$; otherwise \emph{move} by the step
above if $q\le\rho D$; otherwise \emph{refine} without moving.
Assume the same common $L$ and legal segments. At \emph{each}
visited parameter suppose an available routine, if continued there,
produces $q\le\rho\epsilon/(1+\rho)$ in finitely many finite-cost
attempts. Run it whenever neither test passes; do not exit early
and call the result stationary. Then on $\mathcal E$ the procedure
stops with $\|\nabla J\|\le\epsilon$, with number of moves strictly
less than
\[
 \frac{2L(1+\rho)^2}{(1-\rho)^2\epsilon^2}.
\]
Indeed at the target radius either $q\le\rho D$ or
$D+q<(1+\rho)q/\rho\le\epsilon$. At any move,
$D>\epsilon/(1+\rho)$ by failure of the first test, so the one-step
gain exceeds $(1-\rho)^2\epsilon^2/[2L(1+\rho)^2]$. The bounded
return allows only finitely many such moves. Infinite refinement at
the last visited parameter is ruled out by the extra premise, and
the triangle inequality validates the stopping test.

\paragraph{What these counts do not buy.}
The index in \eqref{r42-on-mean} counts executions of the full-radius
rule, which moves whenever $D>q$. The finite-tolerance procedure can
withhold that move to refine; its refining attempts are covered by the
probability event, not by the mean-gradient estimate for that different
rule. Account separately for all actor trajectories (one per whole
unit, shareable across the bank), both comparison endpoints and labels,
fitting data, solves, continuation evaluations, validation, support
and curvature bounds. Pointwise finite refinement is not a uniform
sample or runtime bound. Appendix~\ref{app:stopping} supplies an
explicit cost under a different, identifiable finite-menu and
same-batch readout contract. If only a gradient projected onto a fixed
subspace is certified, the same proof on that affine subspace concerns
\emph{only its projection}; forced rejection at a domain boundary
does not prove even projected stationarity. Neither a small full
gradient nor bounded accumulated gain implies global optimality,
teacher matching, or convergence of the parameters. Direct estimates
of the task gradient with the same radius obey the same optimization
argument; it is not a convergence or efficiency guarantee for the
conference critic game.

\clearpage
\begingroup
\raggedright
\small\setlength{\bibsep}{0pt}
\bibliographystyle{plainnat}
\bibliography{references}
\endgroup
\end{document}